\pdfoutput=1
\documentclass[10pt,twocolumn,letterpaper]{article}

\PassOptionsToPackage{table}{xcolor}
\usepackage[pagenumbers]{cvpr}

\usepackage{cuted} 

\usepackage{currfile} 

\usepackage{caption} 

\usepackage{amsmath,amsfonts,bm}

\def\eqref#1{\textup{(\ref{#1})}}

\def\1{\bm{1}}

\DeclareMathAlphabet{\mathsfit}{\encodingdefault}{\sfdefault}{m}{sl}
\SetMathAlphabet{\mathsfit}{bold}{\encodingdefault}{\sfdefault}{bx}{n}

\usepackage{url}
\usepackage{float}
\usepackage{caption}
\usepackage{placeins}
\usepackage{adjustbox}
\usepackage{tabularx}
\usepackage{amsthm}

\theoremstyle{definition}
\newtheorem{definition}{Definition}[section]
\theoremstyle{plain}
\newtheorem{proposition}{Prop.}[section]

\definecolor{cvprblue}{rgb}{0.21,0.49,0.74}
\usepackage[pagebackref,breaklinks,colorlinks,allcolors=cvprblue]{hyperref}

\def\confName{CVPR}
\def\confYear{2027}

\title{DreamTamer: From Lucky Samples to Reliable Futures in Action Conditioned World Models}
\author{%
Haobo Li\textsuperscript{1,2}, Yanhong Zeng\textsuperscript{2,*},
Zeyu Lou\textsuperscript{3}, ZePeng Lin\textsuperscript{4},
Haoran Qian\textsuperscript{5}\\
Qin Zhao\textsuperscript{6}, Zhihao Xie\textsuperscript{5},
Yujun Shen\textsuperscript{2}, Zhipeng Zhang\textsuperscript{1,*}\\[0.25em]
\normalfont\small\textsuperscript{1}SJTU
\quad\textsuperscript{2}Ant Group
\quad\textsuperscript{3}NJU
\quad\textsuperscript{4}SCUT
\quad\textsuperscript{5}HUST
\quad\textsuperscript{6}ZJU
\quad\textsuperscript{*}Corresponding authors\\[0.2em]
\normalfont\small Project Page: \href{https://robbyant-research.github.io/DreamTamer-projpage/}{\texttt{https://robbyant-research.github.io/DreamTamer-projpage/}}}

\hypersetup{%
  pdftitle={DreamTamer: From Lucky Samples to Reliable Futures in Action Conditioned World Models},
  pdfauthor={Haobo Li, Yanhong Zeng, Zeyu Lou, ZePeng Lin, Haoran Qian, Qin Zhao, Zhihao Xie, Yujun Shen, Zhipeng Zhang}}

\begin{document}
\twocolumn[{%
\renewcommand\twocolumn[1][]{#1}%
\maketitle
\vspace{-2.5em}
\begin{center}
\centering
    \includegraphics[width=0.88\linewidth]{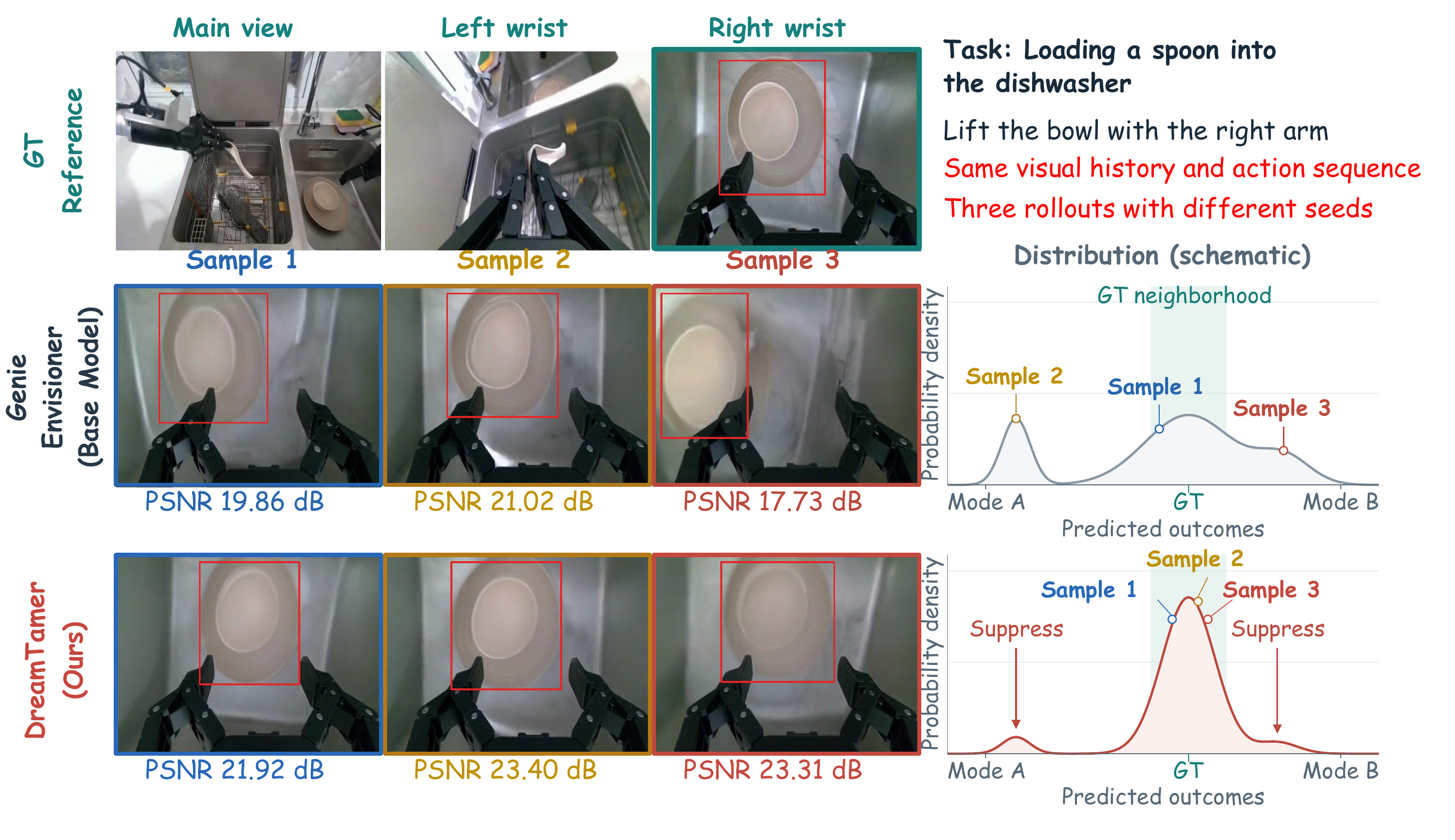}
    \vspace{-0.6em}
    \captionof{figure}{
    \textbf{Same history, same actions, different outcomes.} An action-conditioned world model should predict one outcome for a given history and action sequence, yet the pretrained model does not. Here the robot lifts a bowl with its right arm (ground truth, top). Changing only the sampling seed, the base model places the bowl at a different location in each of three samples (middle row, red boxes), whereas DreamTamer places it at the same location in all three, close to the ground truth (bottom row). Right: DreamTamer shifts probability mass from incorrect outcomes toward the correct one.
    }
    \label{fig:teaser}

\end{center}%
\vspace{-0.6em}
}]

\begin{abstract}
Action-conditioned world models (ACWMs) predict future observations from past frames and robot actions, and are increasingly used in place of real-world interaction for policy learning, planning, and evaluation.
In these settings, a prediction is useful only if it faithfully reflects the consequences of the given actions.
We observe that pretrained ACWMs frequently violate this requirement: under identical observations and actions, changing only the sampling seed can alter the predicted interaction outcome.
By branching the denoising trajectory, we find that this variation originates mainly in the early denoising steps, which determine the interaction, whereas later steps primarily affect visual detail.
We further find that post-training with an image-similarity reward alone can be exploited: the model learns to suppress hard-to-predict arm motion, which raises the reward while contradicting the given actions.
Motivated by these findings, we propose DreamTamer, a reinforcement learning (RL) post-training method that decides \emph{where} to learn, by concentrating optimization on the outcome-determining early steps, and \emph{what} to learn, by combining visual similarity with a motion reward and penalizing low-quality samples.
On Ctrl-World~\citep{guo2026ctrl}, DreamDojo~\citep{gao2026dreamdojo}, and Genie Envisioner~\citep{liao2026genie}, DreamTamer improves both mean and worst-of-four prediction quality and substantially reduces variance across seeds.
Ablations show that each component contributes and that DreamTamer outperforms Flow-GRPO-fast with fewer training steps.
Experiments on real-robot trajectories from RoboArena show that its predictions preserve the outcome of the real execution more often, raising success recall from 72.7\% (Ctrl-World) and 81.3\% (PersistWorld) to 90.6\%.
All training and evaluation code and model checkpoints are publicly available at \url{https://github.com/robbyant-research/DreamTamer}.
\end{abstract}

\section{Introduction}
\label{sec:introduction}

Action-conditioned world models (ACWMs) predict how a scene evolves under robot actions.
Given past observations and a planned action sequence, an ACWM generates future frames that depict the robot's motion, the response of the objects it contacts, and the resulting changes in the scene.
Such models allow candidate actions to be assessed without executing them on a physical robot: Ctrl-World~\citep{guo2026ctrl} uses an ACWM as a simulator for policy post-training, IRASim~\citep{zhu2025irasim} for planning, and DreamDojo~\citep{gao2026dreamdojo} and Genie Envisioner~\citep{liao2026genie} for policy evaluation.

Recent ACWMs are obtained by fine-tuning large video diffusion models~\citep{blattmann2023stable,wan2025wan,ali2025world,agarwal2026cosmos}, which provide strong priors on appearance and motion.
The prediction task, however, differs fundamentally from text- or image-conditioned generation.
A prompt admits many acceptable futures, whereas a fixed history and action sequence correspond to a single physical outcome.
In creative generation, users can draw several samples and keep the best one~\citep{xu2023imagereward,xu2026visionreward}; in planning or evaluation, no ground truth is available to identify the correct sample.
\emph{An ACWM should therefore predict the correct outcome on every sample, not only on a fortunate one.}
Pretrained ACWMs do not meet this requirement.
As shown in Fig.~\ref{fig:teaser}, changing only the seed can relocate a lifted bowl; on RoboArena, the four samples of Ctrl-World are judged to reach different task outcomes for 14.8\% of real-robot trajectories (Sec.~\ref{sec:roboarena_replay}).

\begin{figure*}[t]
    \centering
    \includegraphics[width=\linewidth]{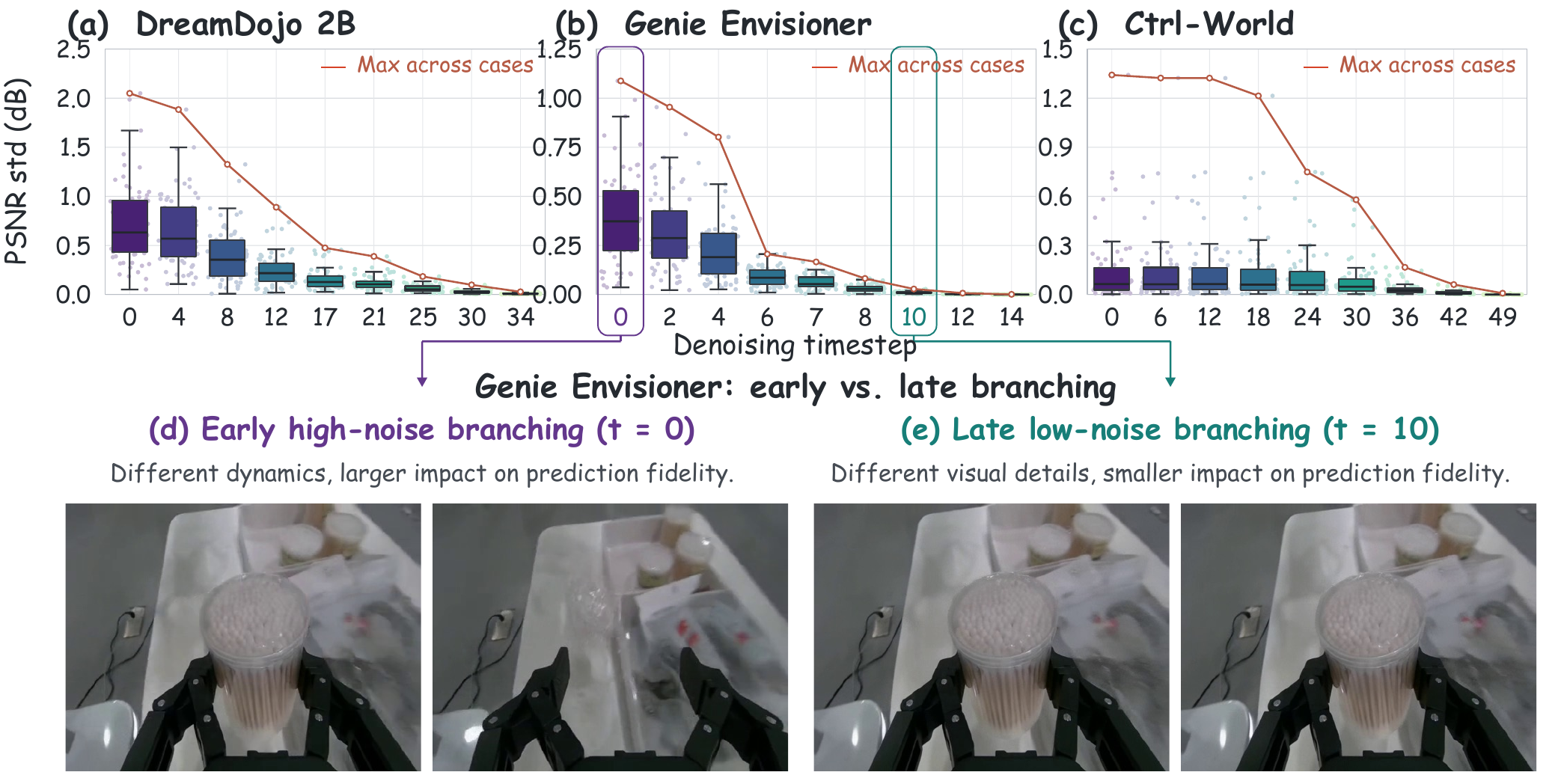}
    \caption{
    \textbf{Early denoising steps determine the interaction.} \textit{Top:} At each denoising step, the same intermediate state is branched into three samples, and the standard deviation of their PSNR is measured (dots: individual cases; boxes: distributions; orange curves: maxima). For all three models, the spread is largest for early branching.
    \textit{Bottom:} In Genie Envisioner~\citep{liao2026genie}, branching at step 0 changes the predicted interaction, whereas branching at step 10 preserves it and alters only visual detail.
}
    \label{fig:sensitivity}
\end{figure*}

Reinforcement learning (RL) is well suited to this problem, as it directly reshapes the distribution of model outputs~\citep{black2024training,liu2026flow}.
Applying it to ACWMs raises two questions.
The first is \emph{where} in the sampling process to apply the training signal.
Branching the denoising trajectory at different steps shows that early branching alters the predicted interaction, whereas late branching mainly changes appearance (Fig.~\ref{fig:sensitivity}).
Yet under standard Flow-GRPO these early steps receive the smallest gradients.
The second is \emph{what} to reward.
The natural choice, visual similarity to the recorded video, can be exploited: because the static background dominates the frame, the model learns to blur or suppress a fast-moving arm, which raises the similarity reward while contradicting the given actions (Fig.~\ref{fig:dreamdojo_reward_hacking}).
Moreover, a higher average reward does not remove low-quality samples.

We address both questions with DreamTamer.
It rescales per-step gradients and samples training steps according to their measured influence, so that learning concentrates on the outcome-determining early steps, and it combines a similarity reward with a motion reward and a downside penalty.

Our contributions are as follows:
\begin{itemize}
    \item \textbf{Analysis of cross-seed variation in ACWMs.} We show that widely used ACWMs predict different interaction outcomes under different seeds despite identical inputs, and trace most of this variation to early denoising steps.
    \item \textbf{Reward hacking under visual similarity.} We show that RL with an image-similarity reward alone can suppress hard-to-predict robot motion while increasing the reward, and that adding a motion reward based on foreground displacement counteracts this failure.
    \item \textbf{DreamTamer, an RL post-training method for reliable prediction.} DreamTamer concentrates optimization on outcome-determining steps through per-step gradient scaling and variance-based step sampling, and suppresses low-quality samples with a downside penalty.
    \item \textbf{Consistent improvements across three ACWMs and on real-robot outcomes.} DreamTamer improves mean and worst-of-four prediction quality and reduces cross-seed variance on Ctrl-World, DreamDojo, and Genie Envisioner, and outperforms Flow-GRPO-fast on DreamDojo. On 128 real-robot trajectories from RoboArena, its predictions agree with the real task outcome more often than those of Ctrl-World and PersistWorld.
\end{itemize}

\section{Related Work}
\label{sec:related_work}

\paragraph{Video diffusion and action-conditioned world models.}
Video diffusion models such as Stable Video Diffusion and Wan learn how scenes look and move from large video datasets~\citep{blattmann2023stable,wan2025wan}.
Cosmos extends such models toward physical-world simulation and action modeling~\citep{ali2025world,agarwal2026cosmos}.
Action-conditioned world models start from these pretrained models and add robot actions as an input~\citep{liu2026confalwm,yang2026syncworld,qin2026dextouchwm,li2026dreamtrue,xue2026uniaction,zhao2026rynnworldlatent,davies2026primesim,dreamx2026dreamxphi,huang2026paiworld,bi2026motus2,xsquare2026wallss}.
They are used to generate extra training data for imitation learning (EVAC~\citep{jiang2025enerverse}), to post-train policies on imagined rollouts (Ctrl-World~\citep{guo2026ctrl}), to run RL inside a learned simulator (World4RL~\citep{jiang2026world4rl}, WoVR~\citep{jiang2026wovr}), to plan (IRASim~\citep{zhu2025irasim}), and to evaluate policies (DreamDojo~\citep{gao2026dreamdojo}, Genie Envisioner~\citep{liao2026genie}, RoboWorld~\citep{jeon2026roboworld}, WorldArena~\citep{shang2026worldarena}).
Unlike open-ended video generation, all of these applications require predictions that are faithful to the given actions, not merely visually realistic.
However, pretrained video models are trained for plausibility, and action following is not directly optimized.
Recent work asks whether ACWMs follow the given actions: WorldSync improves action following with auxiliary supervised losses~\citep{chen2026worldecho}.
Our work therefore focuses on improving prediction fidelity, action conditioning and consistency across sampling seeds.

\paragraph{Reinforcement learning for diffusion models.}
RL enables pretrained diffusion models to optimize task-specific rewards beyond the original denoising objective.
DDPO treats the denoising process as a sequence of decisions~\citep{black2024training}.
Flow-GRPO applies group-relative policy optimization to flow models~\citep{liu2026flow}, and DiffusionNFT instead applies reward-guided updates in the forward process~\citep{zheng2026diffusionnft}.
These methods shift the output distribution toward higher-reward samples and thus provide a natural basis for improving ACWM predictions.
Closer to our work, TempFlow-GRPO and BranchGRPO assign credit to individual denoising steps, using noise-aware weighting and trajectory branching~\citep{he2026tempflow,li2026branchgrpo}.
We build on the branching implementation of Flow-GRPO-fast~\citep{liu2026flow}.
We show that, in ACWMs, most outcome variation originates in early denoising steps and that a similarity reward alone invites motion suppression, and design both the step weighting and the reward accordingly.
PersistWorld~\citep{bardhan2026persistent} also post-trains an ACWM with RL to improve rollout fidelity; DreamTamer differs in targeting cross-sample reliability, concentrating optimization on outcome-determining steps, and rewarding motion fidelity.
RLVR-World~\citep{wu2025rlvrworld} fine-tunes world models with verifiable metric rewards; we improve both the RL algorithm and the reward design for action-conditioned world models.

\section{Method}
\label{sec:method}

\begin{figure*}[t]
    \centering
    \includegraphics[width=\linewidth]{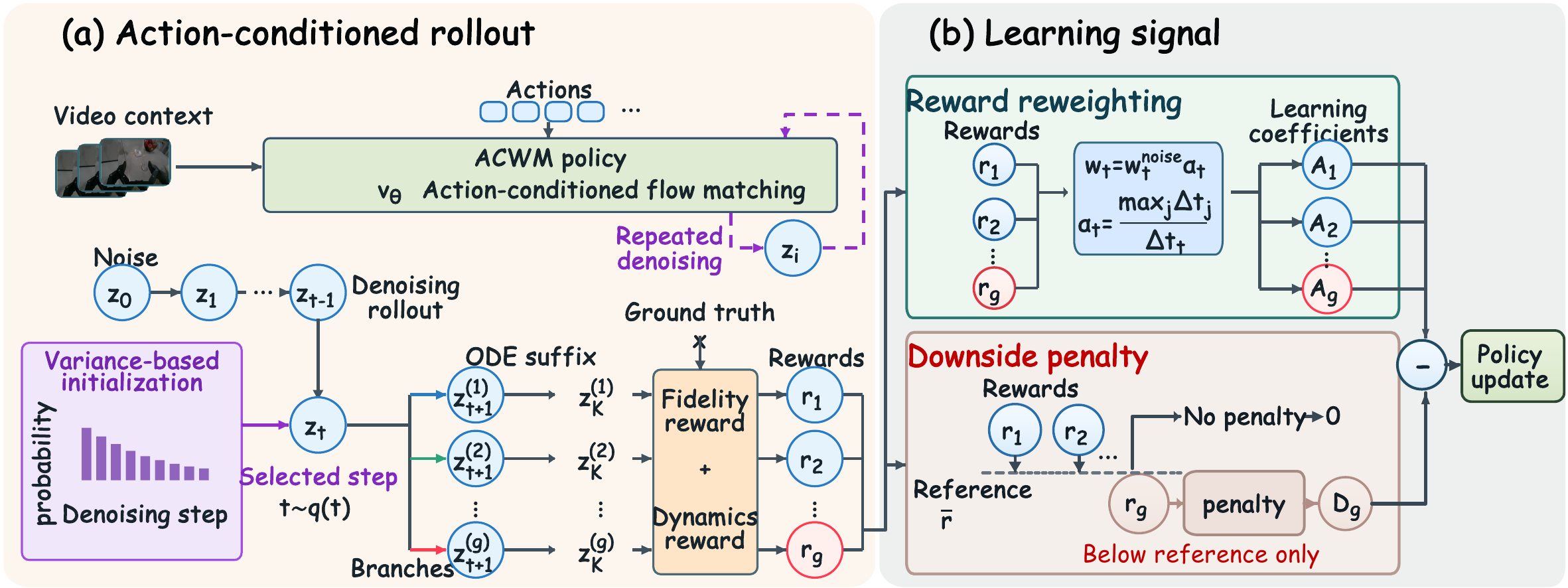}
    \caption{\textbf{Overview of DreamTamer.} (a) The denoising trajectory is branched at a sampled step, and each branch is scored against the ground truth. (b) Reward differences among branches provide the learning signal for that step. DreamTamer rescales this signal per step, samples steps according to their influence on the outcome, and applies a stronger penalty to below-average samples.}
    \label{fig:method_overview}
\end{figure*}

\subsection{Preliminaries}
\label{sec:preliminaries}

\paragraph{Denoising as a policy.}
Each training example $(c,x^\star)\sim\mathcal{D}$ pairs a condition $c=(h,\mathbf{u})$, consisting of past frames $h$ and robot actions $\mathbf{u}$, with the recorded future video $x^\star$.
Given $c$, a model with parameters $\theta$ starts from a noisy latent $z_0$, applies $K$ denoising steps, and decodes the final latent into a video $\hat{x}=D(z_K)$.
Following~\citep{black2024training,liu2026flow}, each denoising step $k\in\{0,\ldots,K-1\}$ is treated as a stochastic action of a policy:
\begin{equation}
\begin{gathered}
    z_{k+1}\sim\pi_{\theta,k}(\cdot\mid z_k,c),
    \\
    \pi_{\theta,k}=\mathcal{N}\!\left(
        \mu_{\theta,k}(z_k,c),\,\nu_k^2 I
    \right),
\end{gathered}
    \label{eq:denoising_policy}
\end{equation}
where $\nu_k$ is the injected noise scale; the step size is $\Delta t_k=\sigma_k-\sigma_{k+1}$ for scheduler levels $\sigma_k$.

\paragraph{Group-relative policy optimization.}
For each condition $c_n$, the current model $\theta_{\mathrm{old}}$ draws $G$ samples, scored by a reward $R$ against the ground truth, with group statistics
\begin{equation}
\begin{gathered}
    \bar R_n=\frac{1}{G}\sum_{i=1}^{G}R_{n,i},
    \quad
    d_{n,i}=R_{n,i}-\bar R_n,
    \\
    v_n=\frac{1}{G-1}\sum_{i=1}^{G}d_{n,i}^{2}.
\end{gathered}
    \label{eq:group_statistics}
\end{equation}
Standard GRPO uses the normalized advantage $A^{\mathrm{grp}}_{n,i}=d_{n,i}/(\sqrt{v_n}+\varepsilon)$, where $\varepsilon>0$ ensures numerical stability.
When we branch at step $k$, all samples share the same state before that step, $z_{n,k}^{(i)}=z_{n,k}$.
For the sampled transitions, we use the policy-gradient objective
\begin{equation}
\begin{aligned}
    \mathcal{J}_{\mathrm{GRPO}}(\theta)
    =\mathbb{E}_{n,i,k}\Big[\,&
      A_{n,i}\log\pi_{\theta,k}
      (z_{n,k+1}^{(i)}\mid z_{n,k},c_n)\\
      &-\beta\,\mathcal{K}_{k,n,i}(\theta)\Big],
\end{aligned}
\label{eq:grpo_surrogate}
\end{equation}
where the sampled transitions and advantages are held fixed during differentiation, and $\mathcal{K}_{k,n,i}$ is an optional KL penalty toward a frozen reference model.
DreamTamer modifies the reward, the advantage, the per-step weighting, and the distribution over $k$ (Sec.~\ref{sec:method_design}).

\subsection{Which Denoising Steps Matter?}
\label{sec:sampling_sensitivity}
We quantify how strongly the randomness at each denoising step affects the final prediction of the pretrained model $\theta$, using the trajectory branching of~\citep{he2026tempflow,liu2026flow}.
For each condition $c_n$, we fix the initial noise and run the sampler up to step $k$, which gives a shared latent $z_{n,k}$.
From this latent, we sample $G$ transitions and complete each with the same deterministic sampler:
\begin{equation}
\begin{gathered}
 z_{n,k+1}^{(i)}\sim\pi_{\theta,k}(\cdot\mid z_{n,k},c_n),\\ \hat{x}_{n,k}^{(i)}=D\!\left(\Phi_{\theta,k+1:K}(z_{n,k+1}^{(i)};c_n)\right),\quad i=1,\ldots,G,
\end{gathered}
 \label{eq:sensitivity_branching}
\end{equation}
where $\Phi_{\theta,k+1:K}$ runs the remaining steps deterministically.
The branches differ only in the noise drawn at step $k$; differences in their final rewards can thus be attributed to it.

Let $R_{n,k}^{(i)}$ be the reward of branch $i$ and $\bar R_{n,k}=G^{-1}\sum_i R_{n,k}^{(i)}$ their mean.
We define the sensitivity of step $k$ as the standard deviation of the branch rewards, averaged over conditions:
\begin{equation}
\begin{gathered}
 S(k)=\frac{1}{N}\sum_{n=1}^{N}s_{n,k},\\ s_{n,k}^{2}=\frac{1}{G-1}\sum_{i=1}^{G}\left(R_{n,k}^{(i)}-\bar R_{n,k}\right)^2.
\end{gathered}
 \label{eq:timestep_sensitivity}
\end{equation}
In Fig.~\ref{fig:sensitivity}, the reward $R$ is PSNR.

The reward spread is concentrated in early steps.
It falls from $0.726$ to $0.008$\,dB for DreamDojo 2B~\citep{gao2026dreamdojo} and from $0.385$ to below $0.001$\,dB for Genie Envisioner~\citep{liao2026genie}.
Ctrl-World~\citep{guo2026ctrl} stays at about $0.145$\,dB up to step $18$ and then drops to $0.03$\,dB at step $36$.
The examples in Fig.~\ref{fig:sensitivity} show the same trend: early branching alters the predicted interaction, whereas late branching changes only visual detail.
Unlike the generic coarse-to-fine behavior of diffusion models, what is decided early here is the \emph{consequence of the actions}, the quantity an ACWM is used to predict.

\subsection{DreamTamer}
\label{sec:method_design}
DreamTamer (Fig.~\ref{fig:method_overview}) trains with the branching procedure above, building on Flow-GRPO-fast~\citep{liu2026flow}.
It changes \emph{what} the model is rewarded for, through a motion-aware reward and a downside penalty, and \emph{where} it learns, through per-step gradient scaling and variance-based step sampling.

\paragraph{Motion-aware reward.}
The similarity reward $R_{\mathrm{sim}}=\mathrm{SSIM}+\mathrm{PSNR}/32-\mathrm{LPIPS}$ follows PersistWorld~\citep{bardhan2026persistent}.
On its own, it can be exploited by suppressing hard-to-predict arm motion (Sec.~\ref{sec:reward_hacking}).
We therefore add a motion term based on the Foreground Displacement Chamfer Error (FDCE)~\citep{wei2026causally}, which tracks foreground points in the predicted and recorded videos and compares their displacements with a symmetric Chamfer distance (lower is better); we reuse the foreground points already selected for branching and evaluate only the region visible in both videos.
With $E_{\mathrm{disp}}$ denoting this error, the reward is
\begin{equation}
R_{n,i}=R_{\mathrm{sim}}(\hat{x}_{n,i},x_n^\star)-\lambda_{\mathrm{dyn}}E_{\mathrm{disp}}(\hat{x}_{n,i},x_n^\star;c_n).
\label{eq:method_reward}
\end{equation}

\paragraph{Downside penalty.}
For an ACWM, a sample far below the group average is a prediction failure rather than a less preferred variant.
A symmetric penalty on deviations from the mean also suppresses good samples and degraded training in our preliminary experiments, so we penalize only the downside:
\begin{equation}
 A_{n,i}=\gamma\left[d_{n,i}-\lambda_{\mathrm{dn}}\min(d_{n,i},0)^2\right],
 \label{eq:method_downside_advantage}
\end{equation}
with $d_{n,i}=R_{n,i}-\bar R_n$ and a fixed scale $\gamma>0$.
Samples above the group mean keep their standard advantage, whereas samples below it receive an extra penalty that grows quadratically with the shortfall.
The resulting objective is a mean--semivariance criterion: it raises the expected reward while penalizing only the lower tail, and in our ablation it lowers the reward variance within each condition.

\begin{figure}[t]
    \centering
    \includegraphics[width=0.8\linewidth]{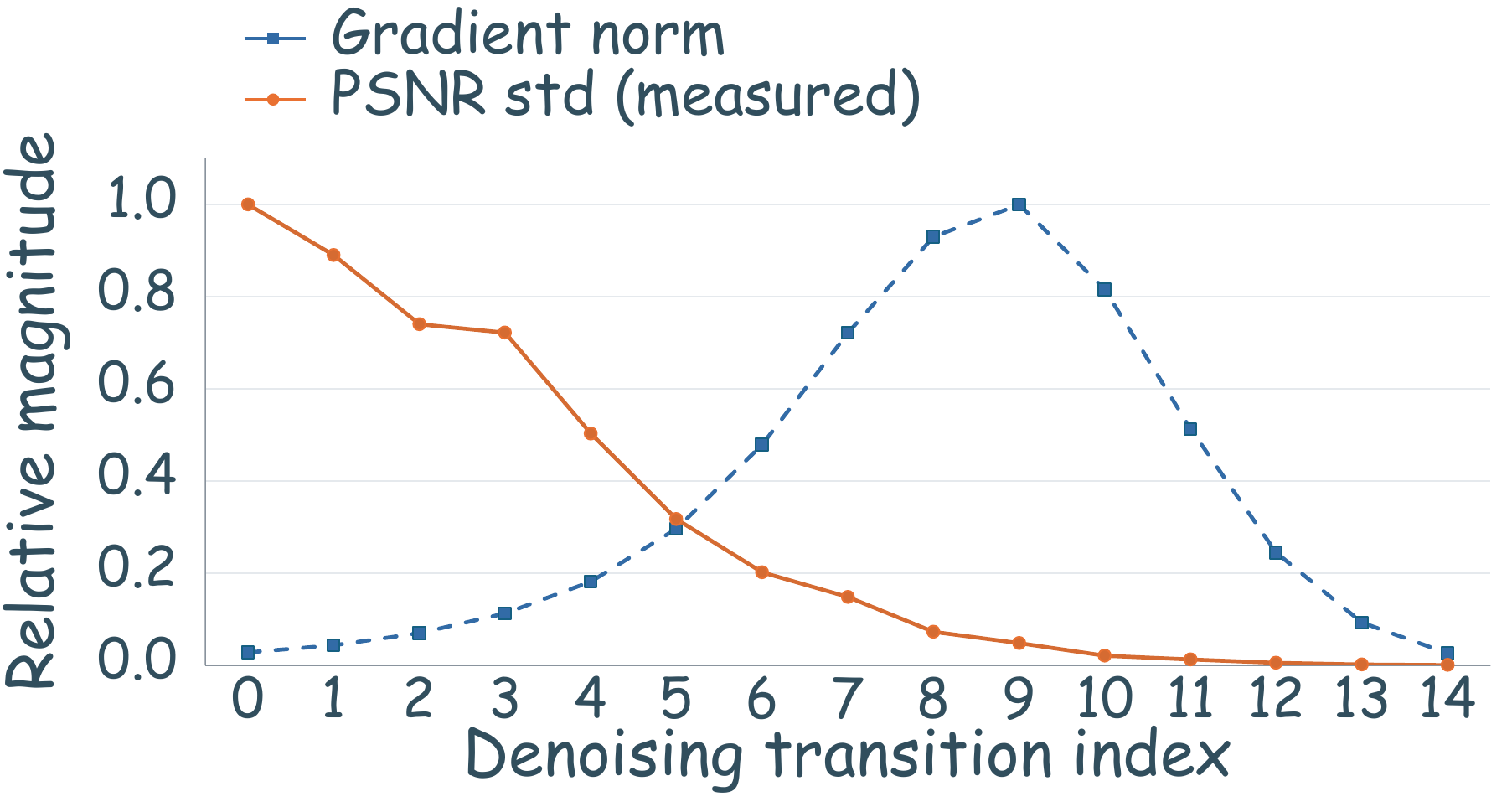}
    \caption{\textbf{Early steps matter most yet get small gradients.}}
    \label{fig:grad_norm_psnr_std}
\end{figure}

\paragraph{Per-step gradient scaling.}
Although early steps determine the outcome, their gradient norms under Flow-GRPO are comparatively small (Fig.~\ref{fig:grad_norm_psnr_std}), so the most influential steps receive the weakest updates.
The gradient at step $k$ carries a factor $\Delta t_k/\nu_k$ that is set by the sampling schedule rather than by the influence of the step (derivation in the supplementary material).
We remove it by weighting step $k$ by $w_k=(\nu_k/\bar\nu)(\Delta t_{\max}/\Delta t_k)$, where $\bar\nu$ is the mean noise scale and $\Delta t_{\max}$ the largest step size; the first factor is the noise weighting of TempFlow-GRPO~\citep{he2026tempflow}.

\paragraph{Variance-based step sampling.}
Gradient scaling balances the magnitude of per-step updates, but not how many training samples each step receives.
Steps with larger reward spread $S(k)$ yield more informative comparisons between branches, so under a fixed branch budget we sample step $k$ with probability
\begin{equation}
 q_k=S(k)\Big/\textstyle\sum_{j=0}^{K-1}S(j),
 \label{eq:timestep_prior}
\end{equation}
computed once from the base model and kept fixed during training.
Under a fixed budget, allocating samples in proportion to reward dispersion minimizes the variance of the reward estimate (derivation in the supplementary material), and it trains faster than uniform sampling (Fig.~\ref{fig:dreamdojo_optimization_ablation}).

\section{Experiments}
\label{sec:experiments}

\subsection{Setup}
\label{sec:setup}

\paragraph{Datasets and base models.}
We post-train three pretrained ACWMs on two robot datasets, covering single-view and multi-view prediction.
On AgiBotWorld-Beta~\citep{bu2025agibot}, DreamDojo~\citep{gao2026dreamdojo} predicts the head view and Genie Envisioner~\citep{liao2026genie} predicts the head view and two wrist views; we hold out validation conditions and evaluate 1,000 short and 750 long (autoregressive) rollouts.
On DROID~\citep{khazatsky2024droid}, we post-train Ctrl-World~\citep{guo2026ctrl} and compare it with the pretrained Ctrl-World and the official PersistWorld~\citep{bardhan2026persistent} on 256 validation windows with two external views and one wrist view.
\paragraph{Implementation details.}
All models are post-trained with LoRA (rank 64) on 32 H20 GPUs, with 16 branches per condition and downside coefficient $\lambda_{\mathrm{dn}}=50$.
Genie Envisioner is trained on the three-view AgiBotWorld-Beta data and DreamDojo on its single-view data, starting from the DreamDojo model trained on AgiBotWorld.
We report the best-validation-reward checkpoint of each model.

\paragraph{Evaluation protocol.}
For each condition, we generate \textbf{four samples} with identical history and actions.
We report PSNR, SSIM~\citep{hore2010image}, LPIPS~\citep{zhang2018unreasonable}, and, for Genie Envisioner and DreamDojo, a foreground displacement error (FDCE, in pixels and capped at 100; definition in the supplementary material) that measures whether the predicted motion matches the recorded motion.
\emph{Mean} averages over the four samples; \emph{worst-of-four} reports the sample with the lowest visual reward $R_{\mathrm{sim}}$ for each condition (the largest error for FDCE); and \emph{variance reduction} is the relative decrease of the across-sample variance versus the baseline, all averaged over conditions.

\subsection{Main Results}
\label{sec:main_results}
\begin{table*}[t]
\centering\footnotesize
\setlength{\tabcolsep}{4.5pt}
\caption{\textbf{Prediction quality and sampling reliability on Genie Envisioner} (four samples per condition; 1,000 short and 750 long conditions). Main is the head view; Wrist averages the two wrist views. See the supplementary material for camera-averaged results.}
\label{tab:genie_results}
\begin{tabular}{llrrrrrrr}
\toprule
& & \multicolumn{4}{c}{Main} & \multicolumn{3}{c}{Wrist} \\
\cmidrule(lr){3-6}\cmidrule(lr){7-9}
Horizon & Model & PSNR $\uparrow$ & LPIPS $\downarrow$ & SSIM $\uparrow$ & FDCE $\downarrow$ & PSNR $\uparrow$ & LPIPS $\downarrow$ & SSIM $\uparrow$ \\
\midrule
\multicolumn{9}{l}{\textit{A. Prediction quality (mean)}} \\
Short & Genie-Envisioner & 25.28 & 0.061 & 0.879 & 3.23 & 23.54 & 0.143 & 0.802 \\
\rowcolor{gray!18}Short & DreamTamer (Ours) & \textbf{26.78} & \textbf{0.053} & \textbf{0.893} & \textbf{2.23} & \textbf{25.06} & \textbf{0.120} & \textbf{0.832} \\
Long & Genie-Envisioner & 22.40 & 0.107 & 0.834 & 6.74 & 20.58 & 0.227 & 0.744 \\
\rowcolor{gray!18}Long & DreamTamer (Ours) & \textbf{23.92} & \textbf{0.092} & \textbf{0.853} & \textbf{5.09} & \textbf{22.04} & \textbf{0.199} & \textbf{0.777} \\
\midrule
\multicolumn{9}{l}{\textit{B. Worst-of-four prediction quality}} \\
Short & Genie-Envisioner & 24.85 & 0.064 & 0.874 & 4.32 & 22.92 & 0.155 & 0.790 \\
\rowcolor{gray!18}Short & DreamTamer (Ours) & \textbf{26.47} & \textbf{0.055} & \textbf{0.891} & \textbf{2.74} & \textbf{24.74} & \textbf{0.124} & \textbf{0.826} \\
Long & Genie-Envisioner & 21.94 & 0.117 & 0.827 & 8.87 & 20.01 & 0.242 & 0.731 \\
\rowcolor{gray!18}Long & DreamTamer (Ours) & \textbf{23.64} & \textbf{0.095} & \textbf{0.850} & \textbf{6.25} & \textbf{21.73} & \textbf{0.207} & \textbf{0.772} \\
\midrule
\multicolumn{9}{l}{\textit{C. Sampling variance reduction (\%; $\uparrow$ better)}} \\
Short & vs. Genie-Envisioner & 63.09 & 84.58 & 71.87 & 71.89 & 71.06 & 86.72 & 71.92 \\
Long & vs. Genie-Envisioner & 60.95 & 87.44 & 85.34 & 70.93 & 68.54 & 73.04 & 76.39 \\
\bottomrule
\end{tabular}
\end{table*}

\begin{figure*}[t]
\centering
\includegraphics[width=0.95\textwidth]{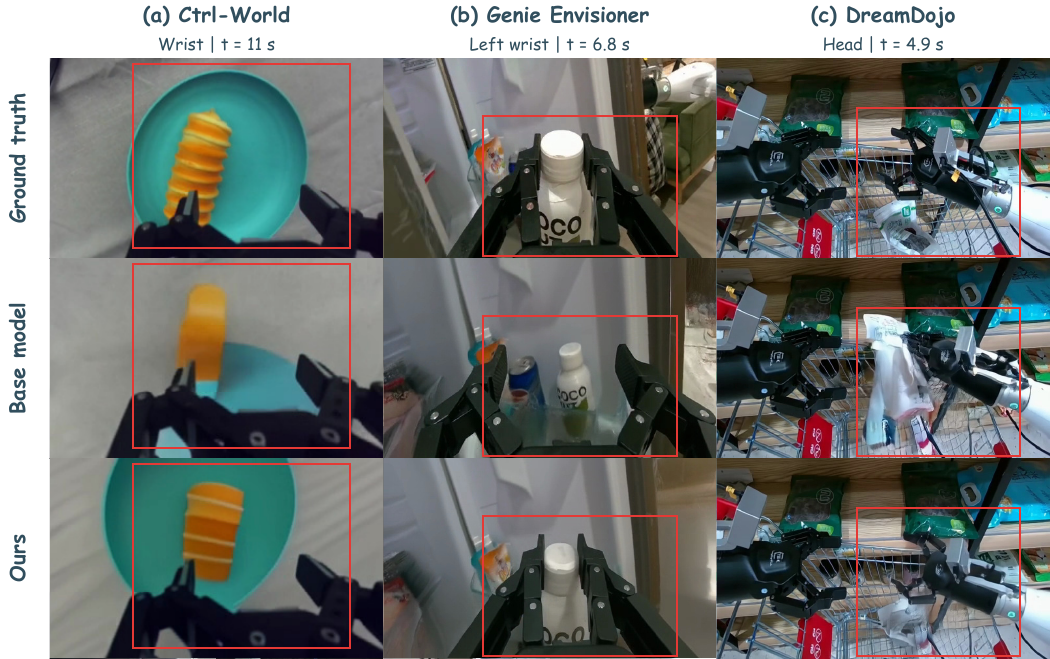}
\caption{\textbf{Qualitative comparisons on three ACWMs.}
Columns show examples from Ctrl-World (wrist view), Genie Envisioner (wrist view), and DreamDojo (head view); rows show the ground truth, the pretrained model, and DreamTamer, from the same condition and initial noise. Red boxes mark the interaction. Full sequences are provided in the supplementary material.}
\label{fig:main_qualitative}
\end{figure*}

\paragraph{Genie Envisioner.}
\label{sec:results_genie}
DreamTamer improves every metric in both views and both horizons (Table~\ref{tab:genie_results}).
For short rollouts, head-view PSNR rises from 25.28 to 26.78\,dB and FDCE drops by 31\% (3.23 to 2.23); for long rollouts, PSNR rises from 22.40 to 23.92\,dB and FDCE drops by 24\%.
Wrist-view PSNR rises from 23.54 to 25.06\,dB (short) and from 20.58 to 22.04\,dB (long).
The seed variance of LPIPS falls by 85--87\% in the head view, and the mean within-condition seed standard deviation of long-rollout FDCE falls from 1.54 to 0.86.
DreamTamer's worst-of-four sample beats the base model's \emph{average} sample on every metric and horizon.

\paragraph{DreamDojo.}
\label{sec:results_dreamdojo}
DreamTamer improves mean and worst-of-four quality for both horizons (Table~\ref{tab:dreamdojo_results}).
PSNR rises from 21.68 to 23.19\,dB for short and from 19.39 to 21.08\,dB for long rollouts, and FDCE drops by 25\% and 17\%.
As on Genie Envisioner, the worst-of-four sample of DreamTamer is better than the average base sample on every metric, for both horizons.
Consistency gains are largest for long rollouts, with seed variance reduced by 93\% (SSIM) and 49\% (FDCE); the within-condition standard deviation of FDCE falls from 2.36 to 1.52 (supplementary material).

\begin{table}[t]
\centering
\footnotesize
\setlength{\tabcolsep}{2pt}
\caption{\textbf{Prediction quality and sampling reliability on DreamDojo} (four samples per condition; 1,000 short, 750 long).}
\label{tab:dreamdojo_results}
\begin{tabularx}{\columnwidth}{@{}lXrrrr@{}}
\toprule
Horizon & Model & PSNR $\uparrow$ & LPIPS $\downarrow$ & SSIM $\uparrow$ & FDCE $\downarrow$ \\
\midrule
\multicolumn{6}{l}{\textit{A. Prediction quality (mean)}} \\
Short & DreamDojo & 21.68 & 0.121 & 0.836 & 11.16 \\
\rowcolor{gray!18}Short & Ours & \textbf{23.19} & \textbf{0.102} & \textbf{0.857} & \textbf{8.35} \\
Long & DreamDojo & 19.39 & 0.189 & 0.779 & 18.66 \\
\rowcolor{gray!18}Long & Ours & \textbf{21.08} & \textbf{0.157} & \textbf{0.816} & \textbf{15.55} \\
\midrule
\multicolumn{6}{l}{\textit{B. Worst-of-four prediction quality}} \\
Short & DreamDojo & 21.00 & 0.132 & 0.825 & 13.11 \\
\rowcolor{gray!18}Short & Ours & \textbf{22.62} & \textbf{0.108} & \textbf{0.852} & \textbf{9.79} \\
Long & DreamDojo & 18.65 & 0.210 & 0.760 & 21.85 \\
\rowcolor{gray!18}Long & Ours & \textbf{20.66} & \textbf{0.165} & \textbf{0.811} & \textbf{17.51} \\
\midrule
\multicolumn{6}{l}{\textit{C. Sampling variance reduction (\%; $\uparrow$ better)}} \\
Short & vs. DreamDojo & 44.62 & 75.88 & 85.27 & 23.88 \\
Long & vs. DreamDojo & 76.10 & 90.15 & 92.86 & 48.78 \\
\bottomrule
\end{tabularx}
\end{table}

\paragraph{DROID.}
\label{sec:results_ctrlworld}
On DROID, DreamTamer outperforms both the pretrained Ctrl-World and PersistWorld, a prior RL post-training method, on every mean and worst-of-four metric in both the external and wrist views (Table~\ref{tab:ctrlworld_results}).
Relative to PersistWorld, external-view PSNR rises from 24.09 to 24.70\,dB and the seed variance of LPIPS drops by 36\%; in the wrist view, PSNR rises from 19.11 to 19.47\,dB and the LPIPS variance drops by 27\%.
Relative to Ctrl-World, the variance drops by 64--86\% across metrics and views.
The foreground displacement error on the two external views also drops, by 15\% and 12\% relative to PersistWorld, and its within-condition standard deviation by 35\% and 28\% (supplementary material).
Fig.~\ref{fig:main_qualitative} shows qualitative examples.

\subsection{Real-Robot Task Outcomes}
\label{sec:roboarena_replay}

When an ACWM is used to evaluate a policy, what matters is whether the predicted video preserves the \emph{outcome} of the execution.
We test this on 128 real-robot trajectories from RoboArena (32 successes and 96 failures).
Each model receives the initial observation and the recorded robot trajectory as actions and generates four videos; a vision-language judge (Qwen3.8) decides from each video whether the task succeeded, and we compare this decision with the real outcome.
We compare the pretrained Ctrl-World, PersistWorld, and DreamTamer, all built on Ctrl-World.

\paragraph{Metrics.}
\emph{Judgeability} is the fraction of videos from which the judge can decide the outcome; \emph{agreement} is the accuracy of the decision; and \emph{success recall} is the fraction of real successes predicted as successes.
For reliability, we report the balanced accuracy of the worst of the four samples, the fraction of trajectories whose four samples lead to the same decision, and the fraction for which all four are correct.

\paragraph{Results.}
DreamTamer is best on all six metrics (Table~\ref{tab:roboarena_replay}).
The largest gain is in success recall, which rises from 72.7\% (Ctrl-World) and 81.3\% (PersistWorld) to 90.6\%: the baselines more often lose a successful interaction, which is the error that matters most when a world model is used to evaluate policies.
Since three of four real executions fail, this measure is more informative than overall agreement, which a model that always predicts failure would already bring to 75\%.
DreamTamer's predictions are also more reliable across samples: all four samples are correct for 78.9\% of trajectories, versus 75.0\% and 68.8\% for the baselines.

\begin{table}[t]
\centering\footnotesize
\setlength{\tabcolsep}{2pt}
\caption{\textbf{Prediction quality and sampling reliability on DROID} (256 windows, four samples each). External: mean of two views.}
\label{tab:ctrlworld_results}
\begin{tabularx}{\columnwidth}{@{}lXrrr@{}}
\toprule
View & Model & PSNR $\uparrow$ & LPIPS $\downarrow$ & SSIM $\uparrow$ \\
\midrule
\multicolumn{5}{l}{\textit{A. Prediction quality (mean)}} \\
External & Ctrl-World & 23.59 & 0.079 & 0.842 \\
External & PersistWorld & 24.09 & 0.073 & 0.854 \\
\rowcolor{gray!18}External & Ours & \textbf{24.70} & \textbf{0.067} & \textbf{0.869} \\
Wrist & Ctrl-World & 18.36 & 0.309 & 0.620 \\
Wrist & PersistWorld & 19.11 & 0.298 & 0.657 \\
\rowcolor{gray!18}Wrist & Ours & \textbf{19.47} & \textbf{0.279} & \textbf{0.666} \\
\midrule
\multicolumn{5}{l}{\textit{B. Worst-of-four quality}} \\
External & Ctrl-World & 23.25 & 0.084 & 0.836 \\
External & PersistWorld & 23.90 & 0.074 & 0.851 \\
\rowcolor{gray!18}External & Ours & \textbf{24.54} & \textbf{0.069} & \textbf{0.867} \\
Wrist & Ctrl-World & 17.95 & 0.322 & 0.609 \\
Wrist & PersistWorld & 18.81 & 0.307 & 0.649 \\
\rowcolor{gray!18}Wrist & Ours & \textbf{19.22} & \textbf{0.286} & \textbf{0.660} \\
\midrule
\multicolumn{5}{l}{\textit{C. Variance reduction (\%; $\uparrow$ better)}} \\
External & vs. Ctrl-World & 68.27 & 86.01 & 80.88 \\
External & vs. PersistWorld & 27.14 & 36.18 & 35.28 \\
Wrist & vs. Ctrl-World & 63.55 & 65.33 & 68.69 \\
Wrist & vs. PersistWorld & 30.98 & 27.41 & 26.65 \\
\bottomrule
\end{tabularx}
\end{table}

\subsection{Ablation Study}
\label{sec:ablation}
All ablations use DreamDojo, four samples per condition, and the 1,000 short-horizon conditions (Table~\ref{tab:ablation_components}).
Panels A and B use the similarity reward only.

\begin{figure}[t]
\centering
\includegraphics[width=\columnwidth]{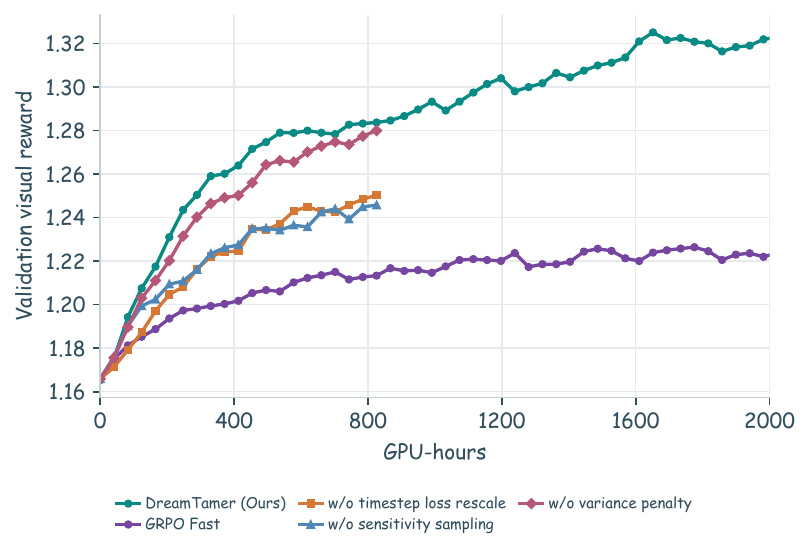}
\caption{\textbf{Training efficiency on DreamDojo.} Validation reward vs.\ GPU-hours. Legend: ``timestep loss rescale'' = gradient scaling, ``sensitivity sampling'' = variance-based step sampling, ``variance penalty'' = downside penalty, ``GRPO Fast'' = Flow-GRPO-fast.}
\label{fig:dreamdojo_optimization_ablation}
\end{figure}

\paragraph{Optimization components.}
Every component contributes (Table~\ref{tab:ablation_components}A).
Removing gradient scaling or variance-based sampling costs about 0.5\,dB PSNR and raises FDCE by more than 1.1 pixels, confirming that \emph{where} the model learns matters.
Removing the downside penalty lowers PSNR by 0.14\,dB and raises FDCE from 9.55 to 9.99.
Against Flow-GRPO-fast, which shares our branching implementation but none of these components, DreamTamer is better on every metric after 800 steps than Flow-GRPO-fast after 1000 (23.32 versus 22.27\,dB PSNR; 9.20 versus 10.95 FDCE), and it reaches a higher training reward at every compute budget (Fig.~\ref{fig:dreamdojo_optimization_ablation}).

\begin{table}[t]
\centering
\footnotesize
\setlength{\tabcolsep}{3pt}
\caption{\textbf{Ablations on DreamDojo.} A: optimization components at 400 steps. B: comparison with Flow-GRPO-fast. A and B use the similarity reward; C varies the reward at 800 steps.}
\label{tab:ablation_components}
\label{tab:dreamdojo_optimization_ablation}
\begin{tabularx}{\columnwidth}{@{}Xrrrr@{}}
\toprule
Variant & PSNR $\uparrow$ & LPIPS $\downarrow$ & SSIM $\uparrow$ & FDCE $\downarrow$ \\
\midrule
\multicolumn{5}{l}{\textit{A. Optimization components (400 steps)}} \\
DreamTamer & \textbf{23.02} & \textbf{0.104} & \textbf{0.857} & \textbf{9.55} \\
w/o gradient scaling & 22.52 & 0.109 & 0.852 & 10.68 \\
w/o variance-based sampling & 22.43 & 0.110 & 0.851 & 10.80 \\
w/o downside penalty & 22.88 & \textbf{0.104} & 0.855 & 9.99 \\
\midrule
\multicolumn{5}{l}{\textit{B. RL baseline}} \\
Flow-GRPO-fast (1000 steps) & 22.27 & 0.113 & 0.848 & 10.95 \\
DreamTamer (800 steps) & \textbf{23.32} & \textbf{0.100} & \textbf{0.862} & \textbf{9.20} \\
\midrule
\multicolumn{5}{l}{\textit{C. Reward design (800 steps)}} \\
Similarity only & \textbf{23.32} & \textbf{0.100} & \textbf{0.862} & 9.20 \\
Similarity + FDCE & 23.25 & \textbf{0.100} & 0.860 & \textbf{8.38} \\
\bottomrule
\end{tabularx}
\end{table}

\begin{table}[t]
\centering
\footnotesize
\setlength{\tabcolsep}{3pt}
\caption{\textbf{Task-outcome prediction on RoboArena} (128 real-robot trajectories, four samples each; \%).}
\label{tab:roboarena_replay}
\begin{tabularx}{\columnwidth}{@{}Xrrr@{}}
\toprule
Metric & Ctrl-World & PersistWorld & Ours \\
\midrule
Judgeability & 79.3 & 84.8 & \textbf{89.1} \\
Agreement with real outcome & 76.4 & 80.7 & \textbf{83.2} \\
Success recall & 72.7 & 81.3 & \textbf{90.6} \\
Worst-sample balanced accuracy & 68.2 & 77.6 & \textbf{79.2} \\
Four-sample outcome agreement & 85.2 & 89.8 & \textbf{91.4} \\
All four samples correct & 68.8 & 75.0 & \textbf{78.9} \\
\bottomrule
\end{tabularx}
\end{table}

\begin{figure}[t]
\centering
\includegraphics[width=\columnwidth]{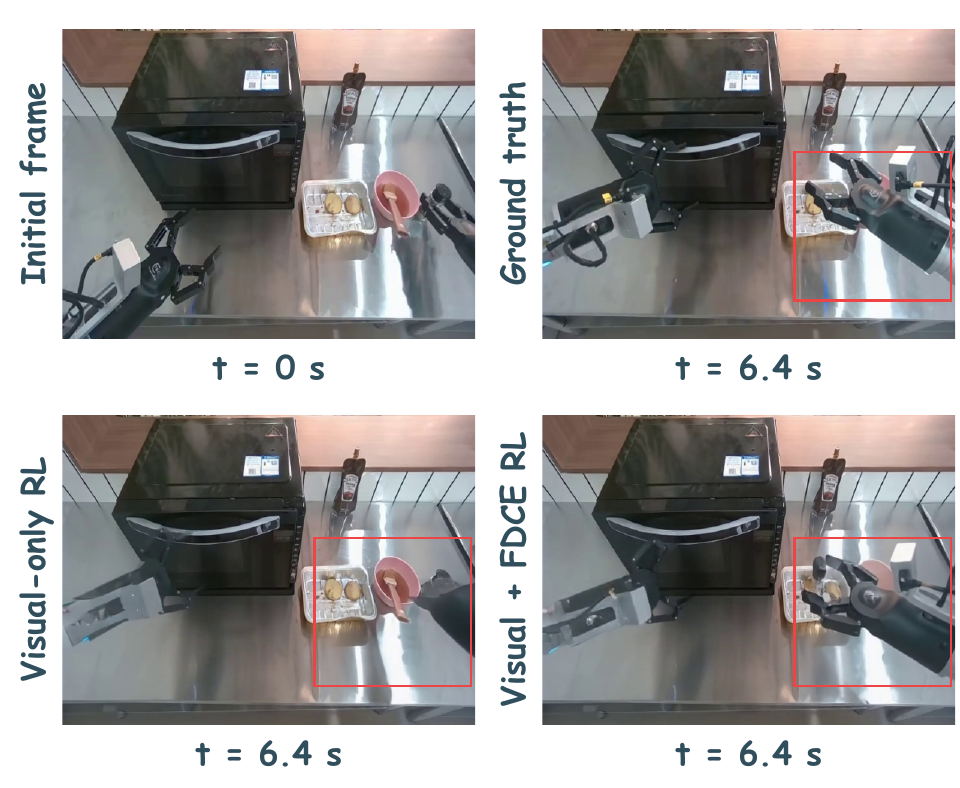}
\caption{\textbf{The similarity reward can favor suppressed motion.} With the similarity reward only, the arm motion is suppressed (red boxes), yet it scores a higher similarity reward.}
\label{fig:dreamdojo_reward_hacking}
\end{figure}

\paragraph{Reward design and reward hacking.}
\label{sec:reward_hacking}
Adding the motion reward lowers FDCE from 9.20 to 8.38 (9\%), while PSNR, LPIPS, and SSIM stay essentially unchanged (Table~\ref{tab:ablation_components}C).
Fig.~\ref{fig:dreamdojo_reward_hacking} compares the two models on the same input.
The similarity-only model largely suppresses the motion of the right arm, which partly fades out of view, whereas the model trained with both rewards follows the reach toward the tray and the subsequent left-arm motion.
Yet the similarity-only prediction obtains the \emph{higher} similarity reward ($1.391$ versus $1.376$), while its FDCE is four times larger ($63.1$ versus $15.0$).
Since the static background dominates the frame, blurring or removing a fast-moving arm costs little under image similarity and can score better than predicting the motion and misplacing it slightly.
The motion reward closes this loophole, since a missing or static arm gives a large displacement error and thus a low reward.

\FloatBarrier
\section{Conclusion}
\label{sec:conclusion}

We studied a fundamental reliability issue in action-conditioned world models: under identical history and actions, different sampling seeds can yield different predicted outcomes.
We traced most of this variation to early denoising steps, and showed that RL with an image-similarity reward alone can be exploited by suppressing robot motion.
DreamTamer addresses both findings by concentrating optimization on the outcome-determining steps and by rewarding faithful motion while penalizing low-quality samples.
On three ACWMs, it improves prediction accuracy, worst-case quality, and cross-seed consistency, and on real-robot trajectories its predictions preserve the task outcome more often than those of prior models.
These results suggest that targeted RL post-training is a general means of making ACWMs reliable enough to stand in for real interaction.

\clearpage
\section*{LLM Usage Statement}
We used LLMs (Claude and ChatGPT) to polish the language of the manuscript and to assist with \LaTeX{} formatting.
The research ideas, experiments, and reported results are the authors' own, and the authors take full responsibility.

{
    \small
    \bibliographystyle{ieeenat_fullname}
    \bibliography{main}
}

\ifdefined\submissiononly\else
\clearpage
\onecolumn
\appendix
\raggedbottom
\setlength{\textfloatsep}{10pt plus 2pt minus 2pt}
\setlength{\intextsep}{9pt plus 2pt minus 2pt}
\setlength{\floatsep}{9pt plus 2pt minus 2pt}
\captionsetup[table]{font=small,skip=4pt}
\newcommand{\apptablestyle}{%
  \fontsize{9}{10}\selectfont
  \renewcommand{\arraystretch}{1.12}%
  \setlength{\aboverulesep}{0.35ex}%
  \setlength{\belowrulesep}{0.50ex}%
  \setlength{\tabcolsep}{4pt}%
}
\section{Appendix}

\subsection{Implementation Details}
\label{sec:dynamics_reward_settings}
\label{sec:dreamdojo_eval_details}

All models are post-trained with LoRA (rank and alpha 64) on 32 H20 GPUs, with 16 branches per condition and downside coefficient $\lambda_{\mathrm{dn}}=50$.
Table~\ref{tab:impl_details} lists the per-model settings.
Genie Envisioner and DreamDojo are trained with the similarity and motion rewards, and Ctrl-World with the similarity reward.
DreamDojo starts from the DreamDojo model trained on AgiBotWorld.
We select the checkpoint with the highest validation reward. The released training code evaluates a fixed panel every 50 optimizer steps.
For Ctrl-World, four updates of 64 branches each correspond to one step in the budget of 1,800 steps.
PersistWorld is evaluated with its official release checkpoint.

\begin{table}[H]
\centering
\apptablestyle
\caption{Per-model training and evaluation settings.}
\label{tab:impl_details}
\begin{tabular}{lccc}
\toprule
& Genie Envisioner & DreamDojo & Ctrl-World \\
\midrule
Training data & AgiBotWorld, 3 views & AgiBotWorld, 1 view & DROID \\
Learning rate & $8\times10^{-5}$ & $4\times10^{-5}$ & $5\times10^{-5}$ \\
GPUs & 32 H20 & 32 H20 & 32 H20 \\
Reward & Sim.\ + FDCE & Sim.\ + FDCE & Sim. \\
Denoising steps & 15 & 35 (UniPC) & 50 (Euler) \\
Selected checkpoint (updates) & $\approx 850$ & 800 & -- \\
Evaluated view(s) & head + 2 wrist & head & 2 external + wrist \\
Resolution & $384\times512$ & $480\times640$ & $192\times320$ \\
Short / long frames & 29 / 104 & 13 / 49 & 57 \\
\bottomrule
\end{tabular}
\end{table}

Long rollouts are generated autoregressively, conditioning each clip on the last predicted frame of the previous one.
Ctrl-World rollouts consist of 14 autoregressive interactions with classifier-free guidance scale 1.

\begin{figure}[!htbp]
\centering
\includegraphics[width=\linewidth]{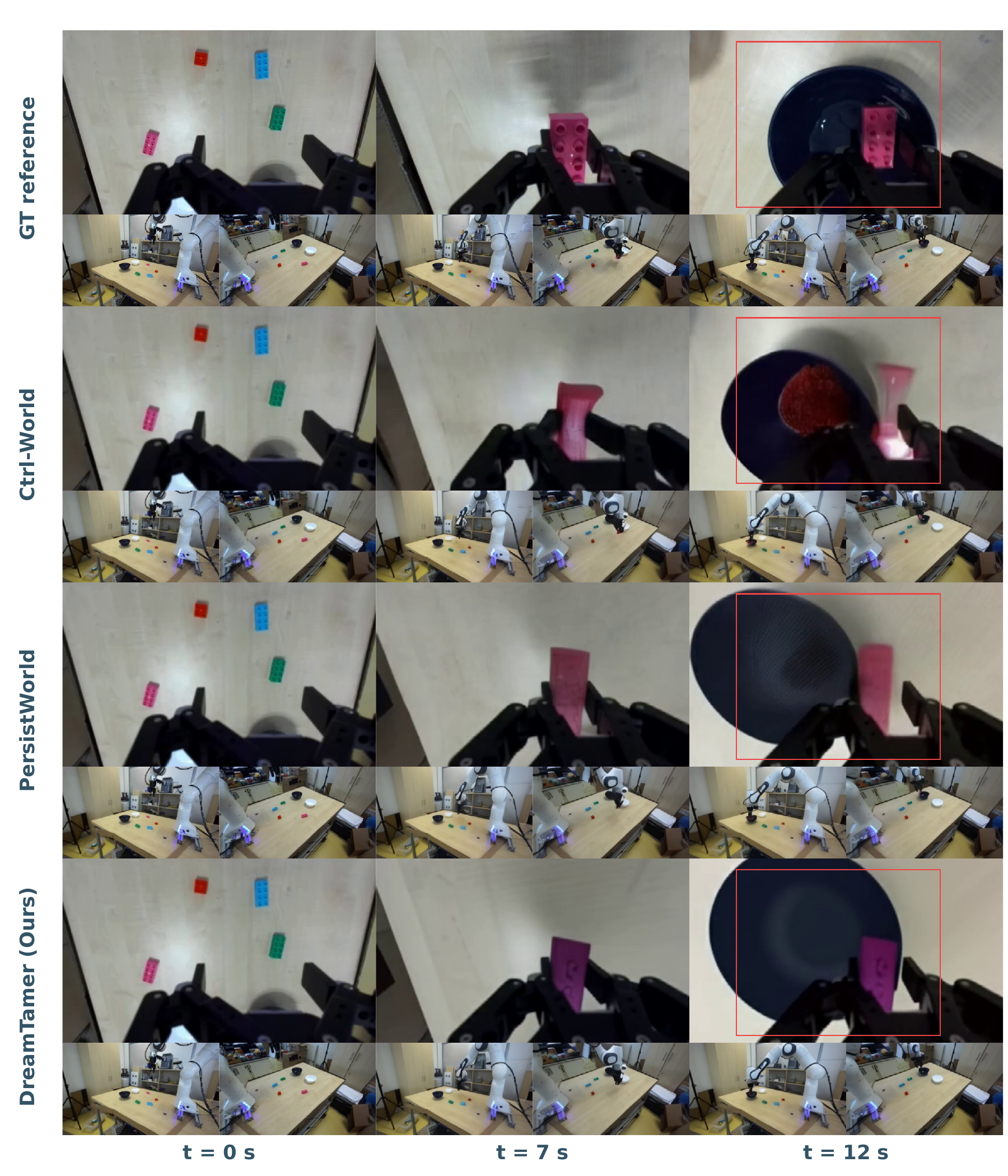}
\caption{\textbf{Real-trajectory replay on RoboArena.}
The task is ``place the pink block into the blue bowl.'' Rows show the recorded real video, Ctrl-World, PersistWorld, and DreamTamer. Each column shows a large wrist view above the left and right external views, at $t=0$, $7$, and $12$\,s. Red boxes mark the same wrist-view region during the placement.}
\label{fig:roboarena_replay_s43}
\end{figure}

\subsection{Evaluation Details}
\label{sec:eval_details}

\paragraph{Statistics.}
For each condition, we compute the mean and the sample variance of every metric over the four samples, and then average over conditions.
Variance reduction is $100\,(1-V_{\mathrm{ours}}/V_{\mathrm{baseline}})$.
For worst-of-four, each model selects, per condition, the sample with the lowest camera-averaged $R_{\mathrm{sim}}$, and all visual metrics and views are reported for that sample; for FDCE, worst-of-four is the largest error over the four samples.
Camera-averaged metrics average the views within each sample before computing statistics.

\paragraph{Foreground Displacement Chamfer Error.}
\label{sec:fdce_definition}
\begin{definition}[FDCE~\citep{wei2026causally}]
\label{def:fdce}
Let $\hat p_i^t$ and $p_j^t$ be foreground point tracks in the generated and reference videos, with anchor frame $t=0$ and $H$ subsequent frames. With displacements
\begin{equation}
 \hat a_i^t=\hat p_i^t-\hat p_i^0,\qquad
 a_j^t=p_j^t-p_j^0,\qquad
 c_{ij}=\frac{1}{H}\sum_{t=1}^{H}\|\hat a_i^t-a_j^t\|_2,
 \label{eq:fdce_track_distance}
\end{equation}
the metric for $N_g$ generated and $N_r$ reference tracks is
\begin{equation}
 \mathrm{FDCE}=\frac{1}{2N_g}\sum_{i=1}^{N_g}\min_{j}c_{ij}+\frac{1}{2N_r}\sum_{j=1}^{N_r}\min_{i}c_{ij}.
 \label{eq:fdce_definition}
\end{equation}
\end{definition}
FDCE compares motion relative to each track's anchor rather than absolute positions.
For the training reward, we reuse the foreground points already selected for branching.

\paragraph{FDCE for evaluation.}
\label{sec:fdce_metric}
For evaluation, we use a fixed-correspondence variant that makes the scores of different models directly comparable.
We sample 16 anchor points on the ground-truth foreground, track the same points in the ground truth and in each prediction, and compare their displacements (Eq.~\ref{eq:fdce_track_distance}) on every future frame where the ground-truth track is visible.
The error of each track--frame pair is capped at 100 pixels, and a pair whose predicted track is lost receives the cap:
\begin{equation}
 \mathrm{FDCE}=\frac{1}{|\mathcal S|}\sum_{(i,t)\in\mathcal S}
 \begin{cases}
 \min(\|\hat a_i^t-a_i^t\|_2,100), & \text{if the predicted track is visible},\\
 100, & \text{otherwise},
 \end{cases}
\end{equation}
where $\mathcal S$ is the set of visible ground-truth track--frame pairs.
All conditions enter the average; a condition without a valid ground-truth reference receives 100.
Because pixel errors depend on resolution, we compare FDCE within model families.

\begin{figure}[!htbp]
\centering
\includegraphics[width=\linewidth]{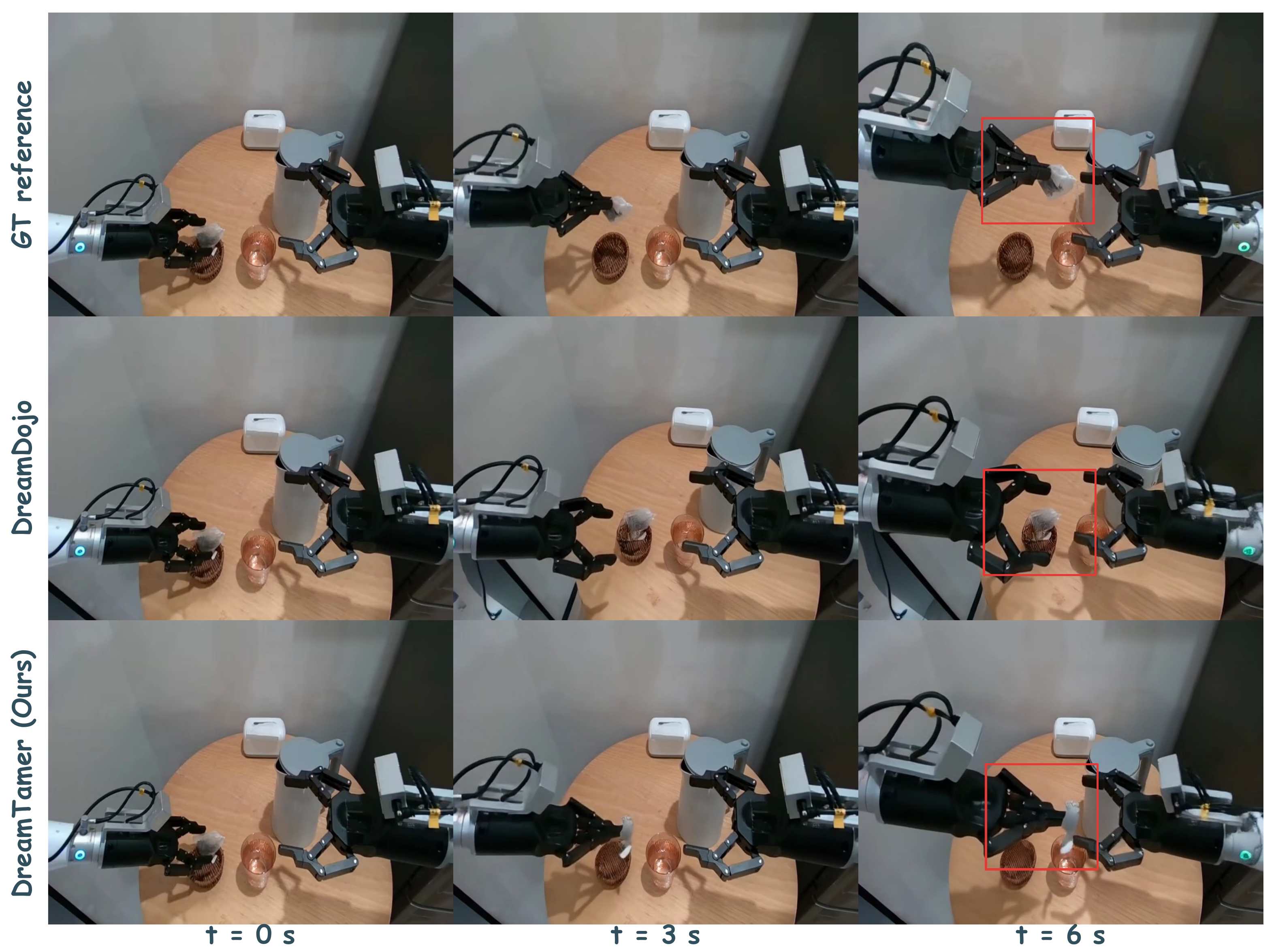}
\caption{\textbf{Tea-bag pickup on DreamDojo.}
Rows show the ground truth, DreamDojo~\citep{gao2026dreamdojo}, and DreamTamer at $t=0$, $3$, and $6$\,s.
The left gripper picks up a tea bag. The base model does not reproduce the pickup and leaves the tea bag in the container, whereas DreamTamer predicts the tea bag being lifted (red boxes).}
\label{fig:appendix_dreamdojo_comparison}
\end{figure}

\subsection{Additional Results}
\label{sec:additional_visualizations}

\paragraph{Visual quality and variability across seeds.}
\label{sec:overall_visual}
Tables~\ref{tab:overall_visual}--\ref{tab:droid_visual_full} give the mean, worst-of-four result, and absolute seed variance for each visual metric. For Overall, we average the three camera scores for each sample before computing the variance over the four seeds. The paired Wrist and External rows average the two corresponding per-camera statistics. DreamDojo predicts a single view, so its head and overall scores coincide.

\begin{table}[H]
\centering\apptablestyle
\caption{Genie Envisioner on AgiBotWorld, with 1,000 short and 750 long conditions. Wrist averages the left and right wrist cameras. All variances are averaged within-condition sample variances. LPIPS and SSIM variances are multiplied by $10^4$ for display. \textbf{Bold} marks the best value per setting and view. Higher PSNR and SSIM and lower LPIPS are better for mean and worst-of-four scores. Lower variance is better for all metrics.}
\label{tab:overall_visual}
\begin{tabular*}{\linewidth}{@{\extracolsep{\fill}}lllrrrrrrrrr@{}}
\toprule
 & & & \multicolumn{3}{c}{PSNR (dB)} & \multicolumn{3}{c}{LPIPS} & \multicolumn{3}{c}{SSIM} \\
\cmidrule(lr){4-6}\cmidrule(lr){7-9}\cmidrule(lr){10-12}
Setting & View & Model & Mean & Worst & Var. & Mean & Worst & Var. & Mean & Worst & Var. \\
\midrule
Short & Head & Base & 25.28 & 24.85 & 0.766 & 0.061 & 0.064 & 0.485 & 0.879 & 0.874 & 0.790 \\
 &  & DreamTamer & \textbf{26.78} & \textbf{26.47} & \textbf{0.283} & \textbf{0.053} & \textbf{0.055} & \textbf{0.075} & \textbf{0.893} & \textbf{0.891} & \textbf{0.222} \\
\midrule
Short & Left wrist & Base & 23.95 & 23.39 & 0.812 & 0.122 & 0.132 & 3.126 & 0.820 & 0.810 & 3.353 \\
 &  & DreamTamer & \textbf{25.38} & \textbf{25.05} & \textbf{0.265} & \textbf{0.104} & \textbf{0.107} & \textbf{0.466} & \textbf{0.845} & \textbf{0.840} & \textbf{1.078} \\
\midrule
Short & Right wrist & Base & 23.13 & 22.45 & 0.938 & 0.163 & 0.178 & 4.976 & 0.784 & 0.770 & 4.653 \\
 &  & DreamTamer & \textbf{24.75} & \textbf{24.43} & \textbf{0.241} & \textbf{0.136} & \textbf{0.140} & \textbf{0.610} & \textbf{0.818} & \textbf{0.812} & \textbf{1.170} \\
\midrule
Short & Wrist & Base & 23.54 & 22.92 & 0.875 & 0.143 & 0.155 & 4.051 & 0.802 & 0.790 & 4.003 \\
 &  & DreamTamer & \textbf{25.06} & \textbf{24.74} & \textbf{0.253} & \textbf{0.120} & \textbf{0.124} & \textbf{0.538} & \textbf{0.832} & \textbf{0.826} & \textbf{1.124} \\
\midrule
Short & Overall & Base & 24.12 & 23.56 & 0.366 & 0.115 & 0.125 & 1.098 & 0.827 & 0.818 & 1.170 \\
 &  & DreamTamer & \textbf{25.64} & \textbf{25.32} & \textbf{0.110} & \textbf{0.098} & \textbf{0.101} & \textbf{0.140} & \textbf{0.852} & \textbf{0.847} & \textbf{0.306} \\
\midrule
Long & Head & Base & 22.40 & 21.94 & 0.774 & 0.107 & 0.117 & 4.250 & 0.834 & 0.827 & 2.575 \\
 &  & DreamTamer & \textbf{23.92} & \textbf{23.64} & \textbf{0.302} & \textbf{0.092} & \textbf{0.095} & \textbf{0.534} & \textbf{0.853} & \textbf{0.850} & \textbf{0.378} \\
\midrule
Long & Left wrist & Base & 20.80 & 20.17 & 1.049 & 0.207 & 0.223 & 6.924 & 0.753 & 0.740 & 5.223 \\
 &  & DreamTamer & \textbf{22.23} & \textbf{21.92} & \textbf{0.302} & \textbf{0.182} & \textbf{0.189} & \textbf{1.936} & \textbf{0.785} & \textbf{0.779} & \textbf{1.338} \\
\midrule
Long & Right wrist & Base & 20.37 & 19.84 & 0.782 & 0.246 & 0.261 & 6.863 & 0.734 & 0.721 & 5.407 \\
 &  & DreamTamer & \textbf{21.85} & \textbf{21.53} & \textbf{0.274} & \textbf{0.217} & \textbf{0.225} & \textbf{1.780} & \textbf{0.770} & \textbf{0.765} & \textbf{1.172} \\
\midrule
Long & Wrist & Base & 20.58 & 20.01 & 0.916 & 0.227 & 0.242 & 6.894 & 0.744 & 0.731 & 5.315 \\
 &  & DreamTamer & \textbf{22.04} & \textbf{21.73} & \textbf{0.288} & \textbf{0.199} & \textbf{0.207} & \textbf{1.858} & \textbf{0.777} & \textbf{0.772} & \textbf{1.255} \\
\midrule
Long & Overall & Base & 21.19 & 20.65 & 0.493 & 0.187 & 0.200 & 3.482 & 0.774 & 0.763 & 2.507 \\
 &  & DreamTamer & \textbf{22.67} & \textbf{22.36} & \textbf{0.150} & \textbf{0.164} & \textbf{0.170} & \textbf{0.636} & \textbf{0.803} & \textbf{0.798} & \textbf{0.430} \\
\bottomrule\end{tabular*}\end{table}

\begin{figure}[!htbp]
\centering
\includegraphics[width=\linewidth]{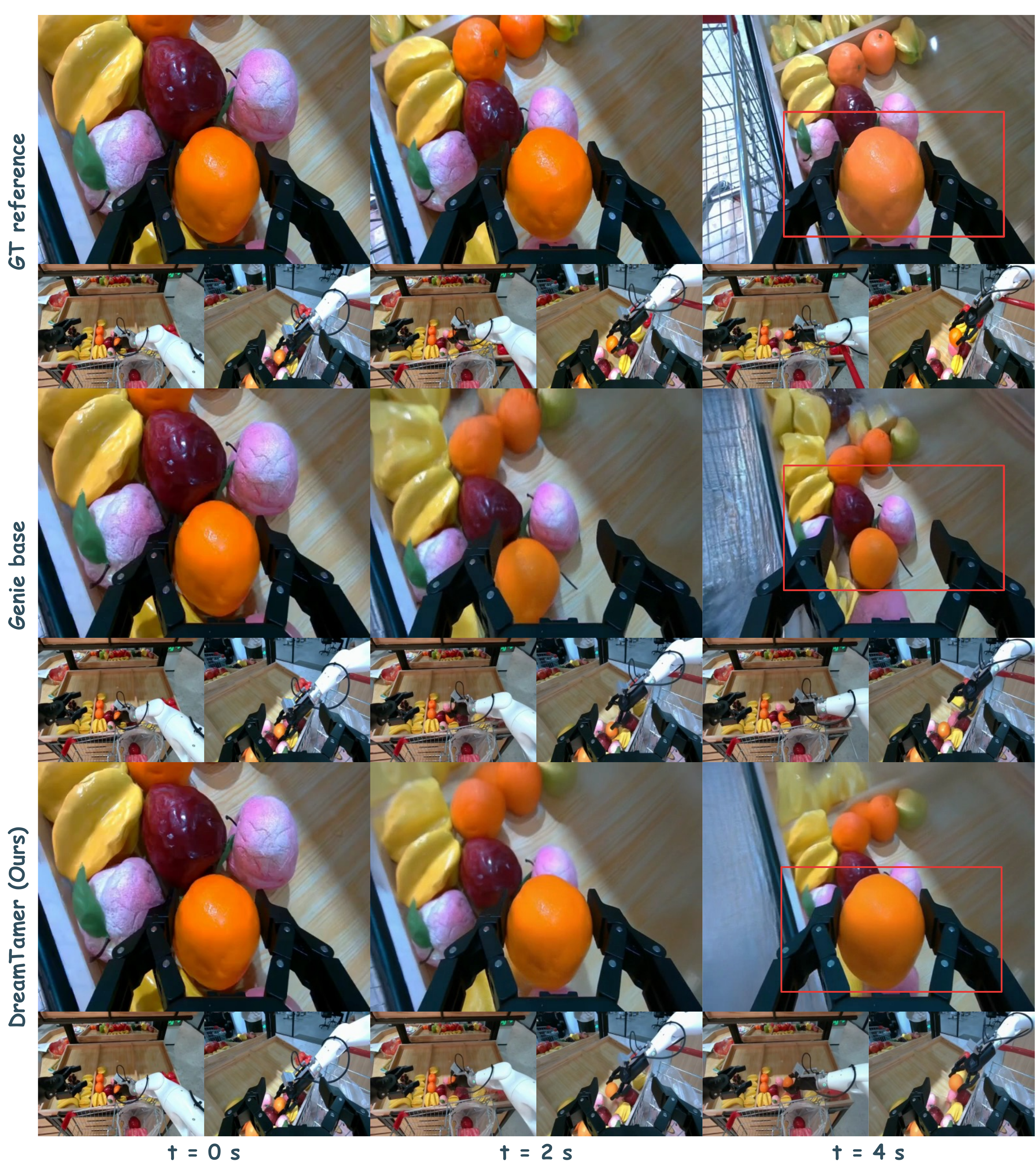}
\caption{\textbf{Grasping and lifting an orange on Genie Envisioner.}
Row groups show the ground truth, Genie Envisioner~\citep{liao2026genie}, and DreamTamer (earlier checkpoint) at $t=0$, $2$, and $4$\,s; each group shows a large wrist view with two context views.
The base model fails to close the fingers around the orange, which remains on the table, whereas DreamTamer reproduces the grasp and lift (red boxes).}
\label{fig:appendix_genie_comparison}
\end{figure}

\begin{table}[H]
\centering\apptablestyle
\caption{DreamDojo on AgiBotWorld, with 1,000 short and 750 long conditions. All variances are averaged within-condition sample variances. LPIPS and SSIM variances are multiplied by $10^4$ for display. \textbf{Bold} marks the best value per setting and view.}
\label{tab:dreamdojo_visual_full}
\begin{tabular*}{\linewidth}{@{\extracolsep{\fill}}lllrrrrrrrrr@{}}
\toprule
 & & & \multicolumn{3}{c}{PSNR (dB)} & \multicolumn{3}{c}{LPIPS} & \multicolumn{3}{c}{SSIM} \\
\cmidrule(lr){4-6}\cmidrule(lr){7-9}\cmidrule(lr){10-12}
Setting & View & Model & Mean & Worst & Var. & Mean & Worst & Var. & Mean & Worst & Var. \\
\midrule
Short & Head / Overall & Base & 21.68 & 21.00 & 0.728 & 0.121 & 0.132 & 2.403 & 0.836 & 0.825 & 2.206 \\
 &  & DreamTamer & \textbf{23.19} & \textbf{22.62} & \textbf{0.403} & \textbf{0.102} & \textbf{0.108} & \textbf{0.580} & \textbf{0.857} & \textbf{0.852} & \textbf{0.325} \\
\midrule
Long & Head / Overall & Base & 19.39 & 18.65 & 1.215 & 0.189 & 0.210 & 10.957 & 0.779 & 0.760 & 6.992 \\
 &  & DreamTamer & \textbf{21.08} & \textbf{20.66} & \textbf{0.291} & \textbf{0.157} & \textbf{0.165} & \textbf{1.080} & \textbf{0.816} & \textbf{0.811} & \textbf{0.499} \\
\bottomrule\end{tabular*}\end{table}

\begin{figure}[!htbp]
\centering
\includegraphics[width=\linewidth]{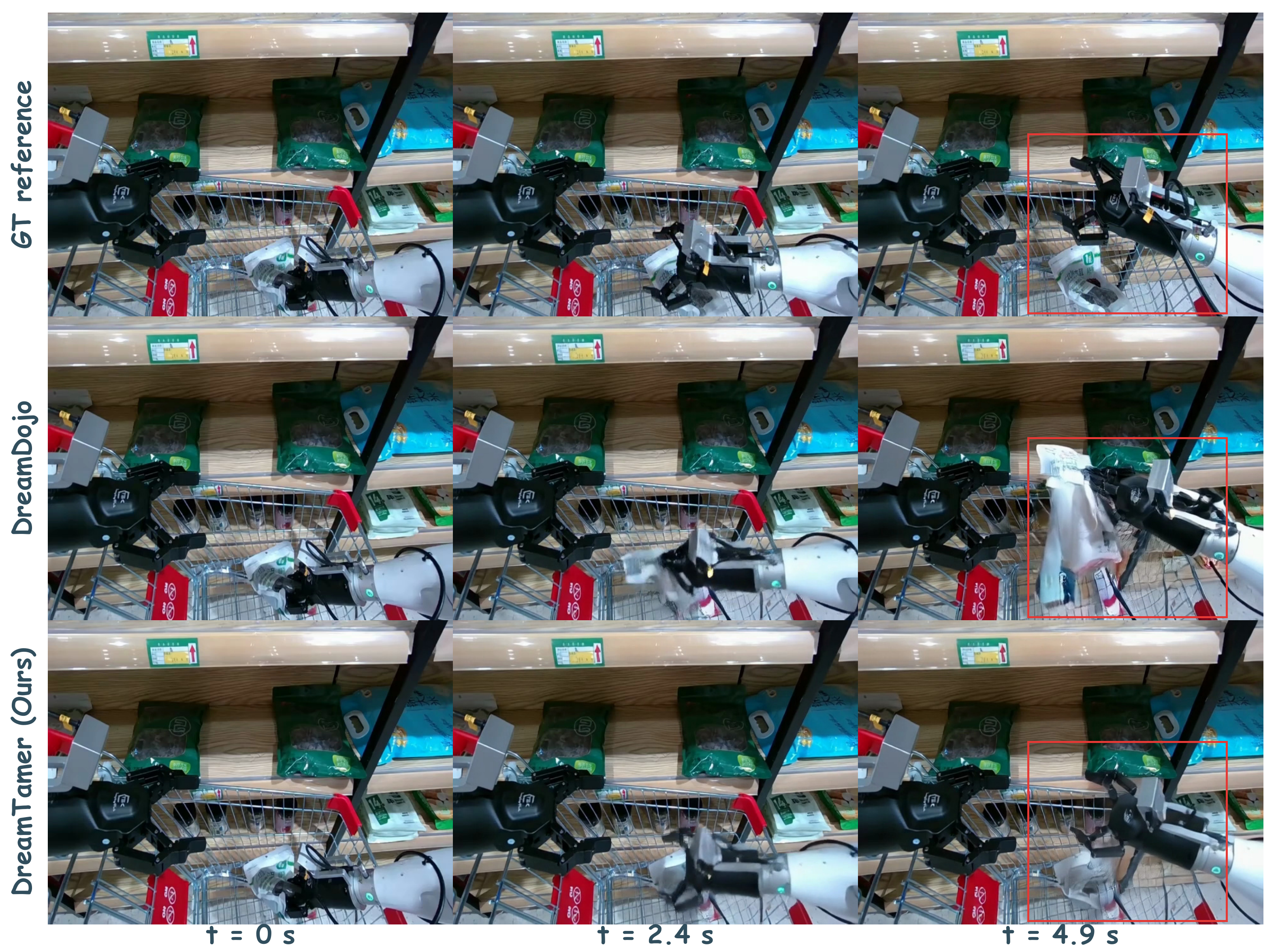}
\caption{\textbf{Package in a shopping cart on DreamDojo.}
Rows show the reference video, DreamDojo, and DreamTamer at $t=0$, $2.4$, and $4.9$\,s.
The right gripper moves away while a package remains in the cart. The base model produces an unnaturally elongated package, whereas DreamTamer keeps it close to its reference shape and location (red boxes).}
\label{fig:appendix_dreamdojo_comparison_2}
\end{figure}

\FloatBarrier
\begin{table}[H]
\centering\apptablestyle
\caption{Ctrl-World, PersistWorld and DreamTamer on 256 DROID conditions. External averages the two external cameras. All variances are averaged within-condition sample variances. LPIPS and SSIM variances are multiplied by $10^4$ for display. \textbf{Bold} marks the best value per setting and view.}
\label{tab:droid_visual_full}
\begin{tabular*}{\linewidth}{@{\extracolsep{\fill}}lllrrrrrrrrr@{}}
\toprule
 & & & \multicolumn{3}{c}{PSNR (dB)} & \multicolumn{3}{c}{LPIPS} & \multicolumn{3}{c}{SSIM} \\
\cmidrule(lr){4-6}\cmidrule(lr){7-9}\cmidrule(lr){10-12}
Setting & View & Model & Mean & Worst & Var. & Mean & Worst & Var. & Mean & Worst & Var. \\
\midrule
Droid & External 1 & Ctrl-World & 23.54 & 23.18 & 0.287 & 0.077 & 0.081 & 0.609 & 0.844 & 0.839 & 0.891 \\
 &  & PersistWorld & 23.99 & 23.80 & 0.126 & 0.071 & 0.073 & 0.159 & 0.855 & 0.852 & 0.331 \\
 &  & DreamTamer & \textbf{24.62} & \textbf{24.46} & \textbf{0.089} & \textbf{0.066} & \textbf{0.067} & \textbf{0.087} & \textbf{0.870} & \textbf{0.868} & \textbf{0.193} \\
\midrule
Droid & External 2 & Ctrl-World & 23.64 & 23.32 & 0.290 & 0.081 & 0.086 & 1.119 & 0.840 & 0.834 & 1.240 \\
 &  & PersistWorld & 24.19 & 24.00 & 0.125 & 0.074 & 0.076 & 0.220 & 0.853 & 0.850 & 0.299 \\
 &  & DreamTamer & \textbf{24.79} & \textbf{24.62} & \textbf{0.094} & \textbf{0.069} & \textbf{0.070} & \textbf{0.155} & \textbf{0.868} & \textbf{0.866} & \textbf{0.215} \\
\midrule
Droid & External & Ctrl-World & 23.59 & 23.25 & 0.289 & 0.079 & 0.084 & 0.864 & 0.842 & 0.836 & 1.066 \\
 &  & PersistWorld & 24.09 & 23.90 & 0.126 & 0.073 & 0.074 & 0.189 & 0.854 & 0.851 & 0.315 \\
 &  & DreamTamer & \textbf{24.70} & \textbf{24.54} & \textbf{0.092} & \textbf{0.067} & \textbf{0.069} & \textbf{0.121} & \textbf{0.869} & \textbf{0.867} & \textbf{0.204} \\
\midrule
Droid & Wrist & Ctrl-World & 18.36 & 17.95 & 0.380 & 0.309 & 0.322 & 3.643 & 0.620 & 0.609 & 2.913 \\
 &  & PersistWorld & 19.11 & 18.81 & 0.201 & 0.298 & 0.307 & 1.740 & 0.657 & 0.649 & 1.243 \\
 &  & DreamTamer & \textbf{19.47} & \textbf{19.22} & \textbf{0.138} & \textbf{0.279} & \textbf{0.286} & \textbf{1.263} & \textbf{0.666} & \textbf{0.660} & \textbf{0.912} \\
\midrule
Droid & Overall & Ctrl-World & 21.85 & 21.48 & 0.158 & 0.156 & 0.163 & 0.797 & 0.768 & 0.761 & 0.738 \\
 &  & PersistWorld & 22.43 & 22.20 & 0.067 & 0.148 & 0.152 & 0.282 & 0.788 & 0.784 & 0.251 \\
 &  & DreamTamer & \textbf{22.96} & \textbf{22.76} & \textbf{0.050} & \textbf{0.138} & \textbf{0.141} & \textbf{0.194} & \textbf{0.801} & \textbf{0.798} & \textbf{0.178} \\
\bottomrule\end{tabular*}\end{table}

\begin{figure}[!htbp]
\centering
\includegraphics[width=\linewidth]{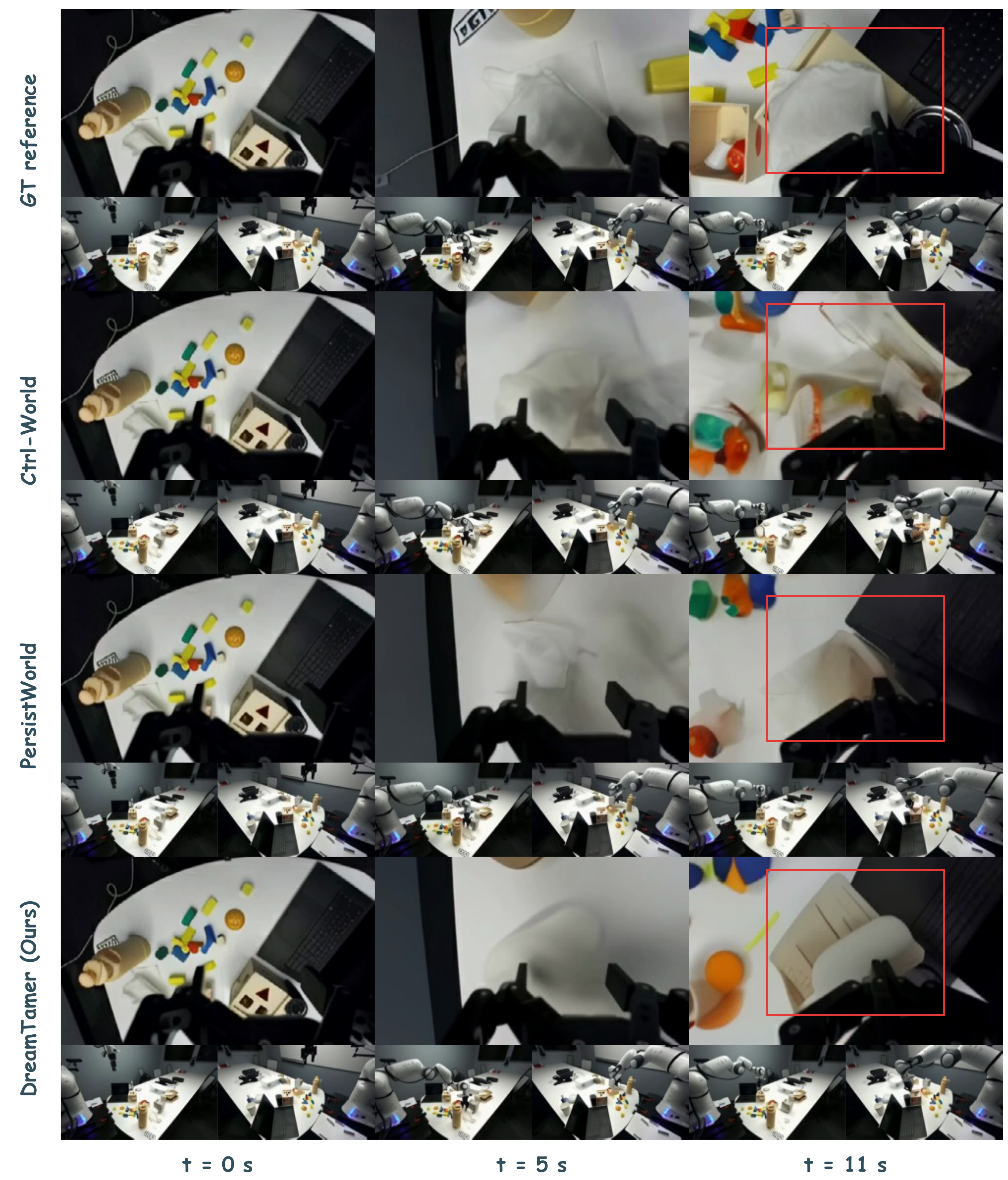}
\caption{\textbf{Multi-view prediction on DROID.}
Row groups show the ground truth, Ctrl-World~\citep{guo2026ctrl}, PersistWorld~\citep{bardhan2026persistent}, and DreamTamer (earlier checkpoint) at $t=0$, $5$, and $11$\,s; each group shows a large wrist view above two external views.
The robot manipulates a tissue near a box.
Ctrl-World and PersistWorld fail to reproduce the tissue manipulation and distort the box, whereas DreamTamer reproduces the interaction and preserves the tissue and box (red boxes).}
\label{fig:appendix_ctrlworld_comparison}
\end{figure}

\begin{table}[H]
\centering\apptablestyle
\caption{Percent reduction in within-condition seed variance for DreamTamer relative to each baseline, computed before rounding. FDCE is measured on the head view for Genie Envisioner and DreamDojo.}
\begin{tabular}{llllrrrr}\toprule
Family & Setting & View & Baseline & PSNR & LPIPS & SSIM & FDCE \\ \midrule
Genie & Short & Head & Base & 63.09 & 84.58 & 71.87 & 71.89 \\
Genie & Short & Wrist & Base & 71.06 & 86.72 & 71.92 & -- \\
Genie & Short & Overall & Base & 70.03 & 87.23 & 73.87 & -- \\
Genie & Long & Head & Base & 60.95 & 87.44 & 85.34 & 70.93 \\
Genie & Long & Wrist & Base & 68.54 & 73.04 & 76.39 & -- \\
Genie & Long & Overall & Base & 69.58 & 81.73 & 82.84 & -- \\
DreamDojo & Short & Head / Overall & Base & 44.62 & 75.88 & 85.27 & 23.88 \\
DreamDojo & Long & Head / Overall & Base & 76.10 & 90.15 & 92.86 & 48.78 \\
DROID & DROID & External & Ctrl-World & 68.27 & 86.01 & 80.88 & -- \\
DROID & DROID & External & PersistWorld & 27.14 & 36.18 & 35.28 & -- \\
DROID & DROID & Wrist & Ctrl-World & 63.55 & 65.33 & 68.69 & -- \\
DROID & DROID & Wrist & PersistWorld & 30.98 & 27.41 & 26.65 & -- \\
DROID & DROID & Overall & Ctrl-World & 68.49 & 75.70 & 75.91 & -- \\
DROID & DROID & Overall & PersistWorld & 26.01 & 31.38 & 29.09 & -- \\
\bottomrule\end{tabular}\end{table}

\paragraph{FDCE dispersion across samples.}
\label{sec:fdce_dispersion}
Table~\ref{tab:formal_fdce_ma_details} reports, in addition to the mean and worst-of-four FDCE of the main tables, the within-condition standard deviation and variance across the four samples.
DreamTamer reduces both in all four settings.

\begin{table}[H]
\centering
\apptablestyle
\caption{FDCE statistics over four samples per condition. Std is the mean within-condition standard deviation; variance is the mean within-condition sample variance. \textbf{Bold} marks the lowest value within each model family and horizon.}
\label{tab:formal_fdce_ma_details}
\begin{tabular}{llrrrr}
\toprule
Model family / horizon & Model & Mean & Worst-of-four & Std & Variance \\
\midrule
DreamDojo / short & Base & 11.16 & 13.11 & 1.47 & 7.57 \\
DreamDojo / short & DreamTamer & \textbf{8.35} & \textbf{9.79} & \textbf{1.11} & \textbf{5.76} \\
DreamDojo / long & Base & 18.66 & 21.85 & 2.36 & 17.91 \\
DreamDojo / long & DreamTamer & \textbf{15.55} & \textbf{17.51} & \textbf{1.52} & \textbf{9.17} \\
Genie / short & Base & 3.23 & 4.32 & 0.80 & 1.91 \\
Genie / short & DreamTamer & \textbf{2.23} & \textbf{2.74} & \textbf{0.37} & \textbf{0.54} \\
Genie / long & Base & 6.74 & 8.87 & 1.54 & 7.58 \\
Genie / long & DreamTamer & \textbf{5.09} & \textbf{6.25} & \textbf{0.86} & \textbf{2.20} \\
\bottomrule
\end{tabular}
\end{table}

\begin{figure}[!htbp]
\centering
\includegraphics[width=\linewidth]{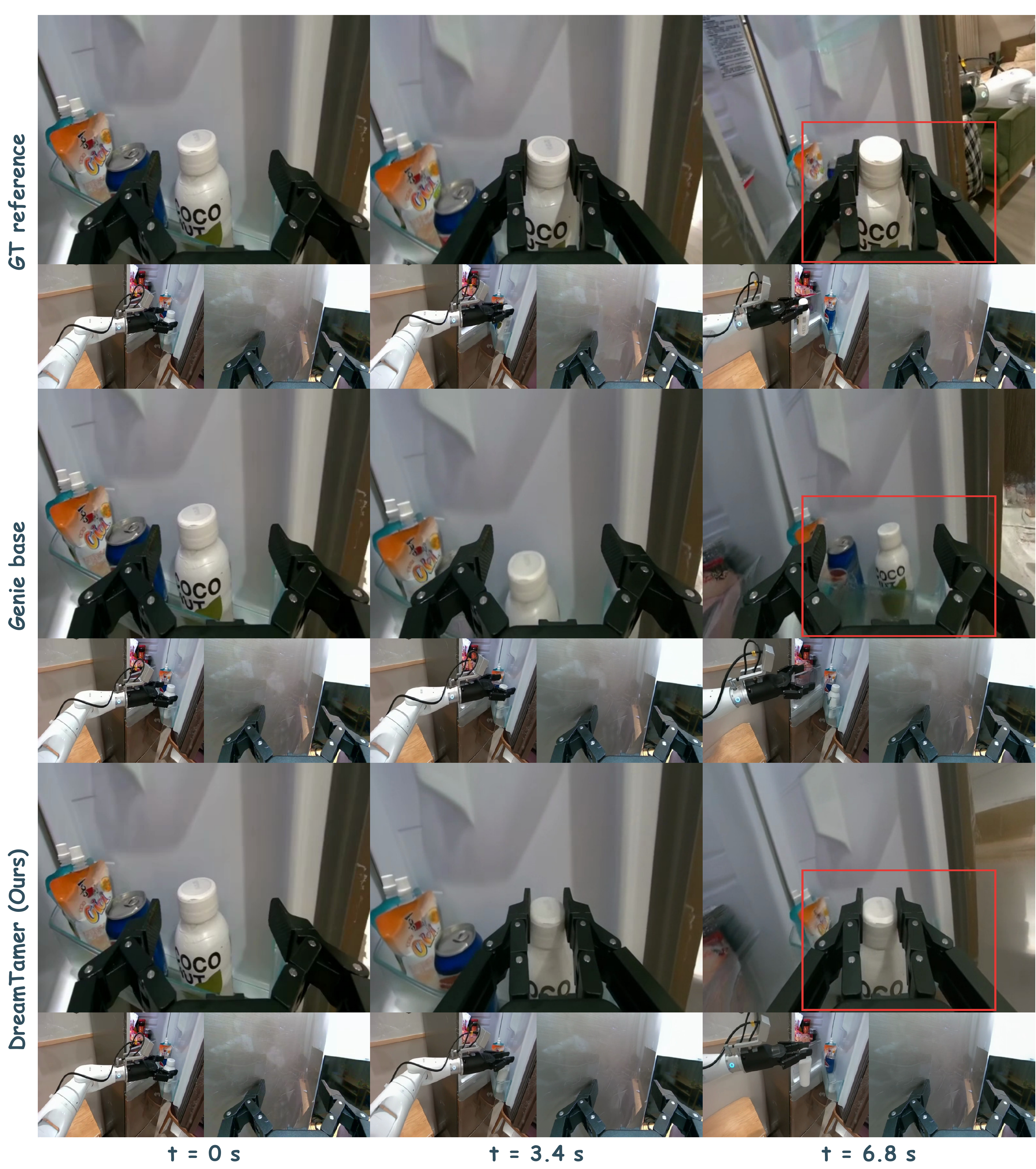}
\caption{\textbf{Retrieving a bottle on Genie Envisioner} (long rollout).
Row groups show the reference video, Genie Envisioner, and DreamTamer at $t=0$, $3.4$, and $6.8$\,s; each group shows a large left-wrist view above the head and right-wrist views.
The base model leaves the bottle in the door shelf as the gripper retracts, whereas DreamTamer keeps the bottle between the fingers (red boxes).}
\label{fig:appendix_genie_comparison_2}
\end{figure}

\paragraph{Motion error on DROID.}
\label{sec:ctrlworld_fdce_supplement}
We also evaluate the foreground displacement error on the two external views of DROID, using up to 16 ground-truth anchors shared across models and samples, on the windows with at least four common tracks (232 of 256 per view).
DreamTamer reduces the mean error by 15\% and 12\% and the within-condition standard deviation by 35\% and 28\% relative to PersistWorld (Table~\ref{tab:ctrlworld_fdce_supplement}).

\begin{table}[H]
\centering
\apptablestyle
\setlength{\tabcolsep}{4pt}
\caption{External-view displacement error on DROID. Std is the mean within-condition standard deviation over four samples; worst is the largest error per condition. \textbf{Bold} marks the lowest value in each column for the same external view.}
\label{tab:ctrlworld_fdce_supplement}
\begin{tabular}{llrrrr}
\toprule
Model & View & Mean $\downarrow$ & Std $\downarrow$ & Worst $\downarrow$ & Tracking failures \\
\midrule
PersistWorld & External 1 & 1.91 & 0.30 & 2.32 & 54/1020 \\
PersistWorld & External 2 & 2.03 & 0.29 & 2.44 & \textbf{28/1024} \\
DreamTamer & External 1 & \textbf{1.63} & \textbf{0.19} & \textbf{1.88} & \textbf{52/1020} \\
DreamTamer & External 2 & \textbf{1.79} & \textbf{0.21} & \textbf{2.07} & 35/1024 \\
\bottomrule
\end{tabular}
\end{table}

\begin{figure}[!htbp]
\centering
\includegraphics[width=\linewidth]{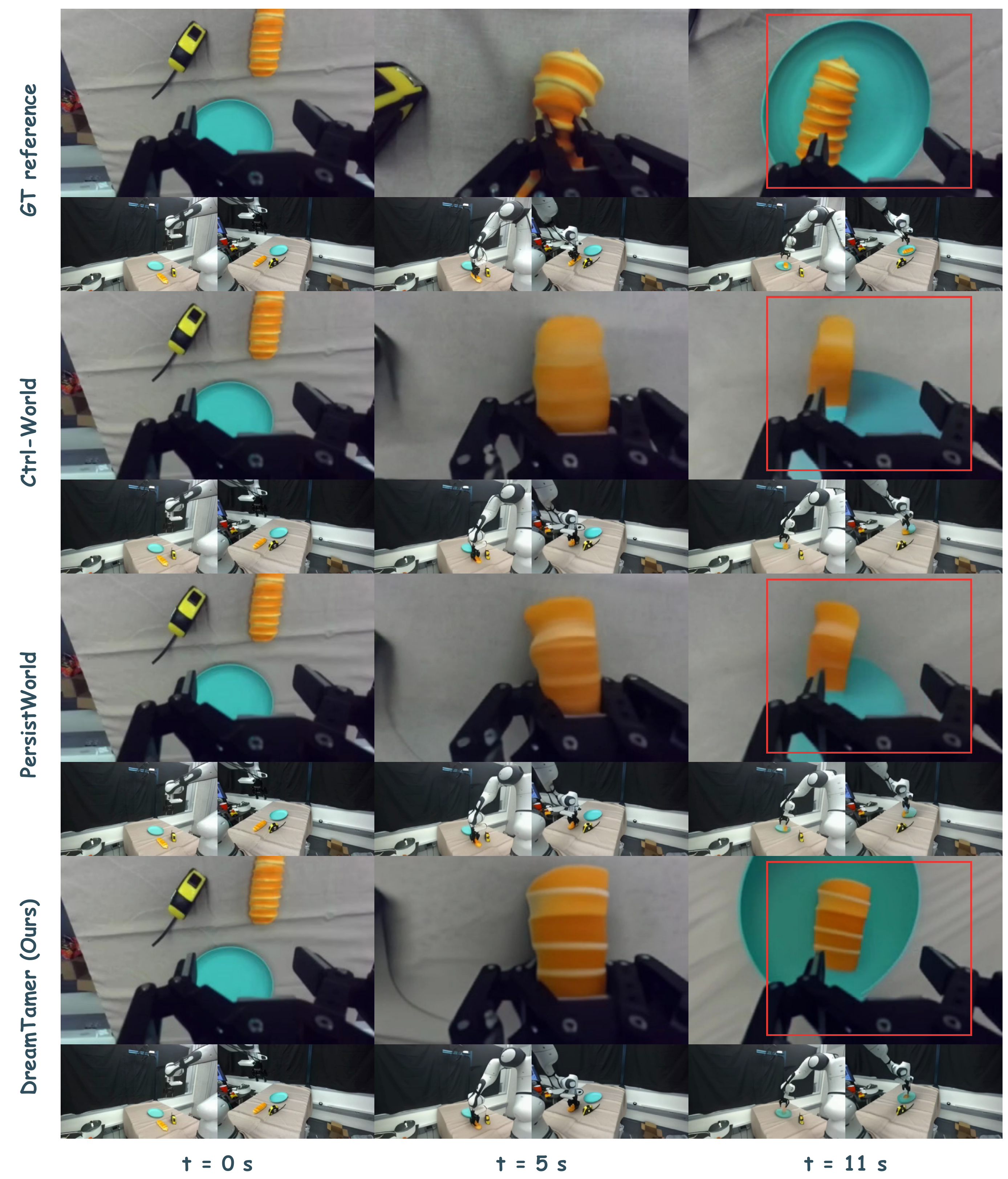}
\caption{\textbf{Multi-view prediction on a RoboArena episode} (``Put the food on the plate'').
Row groups show the reference video, Ctrl-World, PersistWorld, and DreamTamer at $t=0$, $5$, and $11$\,s.
At the final time step, DreamTamer matches the reference arrangement of the food and plate, while both baselines predict a smaller plate that is only partly visible in the wrist view (red boxes).}
\label{fig:appendix_ctrlworld_comparison_2}
\end{figure}

\subsection{Derivation of Per-Step Gradient Scaling}
\label{sec:transition_scale_derivation}

Fix a condition $c_n$, a step $k$ with prefix state $z_{n,k}$, and a sampled branch $i$.
The Gaussian policy in Eq.~\eqref{eq:denoising_policy} has standard deviation $\nu_k$ and mean
\begin{equation}
 \mu_{\theta,k}(z_{n,k},c_n)=z_{n,k}+\Delta t_k\, b_{\theta,k}(z_{n,k},c_n),
 \label{eq:appendix_euler_step}
\end{equation}
where $b_{\theta,k}$ is the sampler drift.
The behavior policy generates the branch as $z_{n,k+1}^{(i)}=\mu_{\theta_{\mathrm{old}},k}(z_{n,k},c_n)+\nu_k\epsilon_{n,k}^{(i)}$ with $\epsilon_{n,k}^{(i)}\sim\mathcal{N}(0,I)$.

\begin{proposition}[Per-step gradient scale]
\label{prop:transition_scale}
Let $\ell_{k,n,i}(\theta)=A_{n,i}\log\pi_{\theta,k}(z_{n,k+1}^{(i)}\mid z_{n,k},c_n)$ with $A_{n,i}$ fixed, and let $B_{n,k}=\partial b_{\theta,k}(z_{n,k},c_n)/\partial\theta$ at $\theta_{\mathrm{old}}$. Then
\begin{equation}
 g_{k,n,i}:=\nabla_\theta\ell_{k,n,i}\big|_{\theta_{\mathrm{old}}}
 =\frac{\Delta t_k}{\nu_k}A_{n,i}B_{n,k}^{\mathsf T}\epsilon_{n,k}^{(i)}.
 \label{eq:appendix_local_gradient}
\end{equation}
With $w_k^{\mathrm{noise}}=\nu_k/\bar\nu$, where $\bar\nu=K^{-1}\sum_j\nu_j$, and $w_k=w_k^{\mathrm{noise}}\Delta t_{\max}/\Delta t_k$,
\begin{equation}
 w_k\,g_{k,n,i}=\frac{\Delta t_{\max}}{\bar\nu}A_{n,i}B_{n,k}^{\mathsf T}\epsilon_{n,k}^{(i)},
 \label{eq:appendix_scaled_gradient}
\end{equation}
whose scalar coefficient no longer depends on $k$.
\label{eq:appendix_noise_weight}
\end{proposition}

\begin{proof}
For $y=z_{n,k+1}^{(i)}$, the log-density is $\log\pi_{\theta,k}(y)=-\|y-\mu_{\theta,k}\|^2/(2\nu_k^2)+\mathrm{const}$, so
$\nabla_\theta\log\pi_{\theta,k}(y)=\nu_k^{-2}J_\theta^{\mathsf T}(y-\mu_{\theta,k})$ with $J_\theta=\partial\mu_{\theta,k}/\partial\theta$.
By Eq.~\eqref{eq:appendix_euler_step}, $J_{\theta_{\mathrm{old}}}=\Delta t_k B_{n,k}$, and $y-\mu_{\theta_{\mathrm{old}},k}=\nu_k\epsilon_{n,k}^{(i)}$.
Substituting gives $\nabla_\theta\log\pi_{\theta,k}|_{\theta_{\mathrm{old}}}=(\Delta t_k/\nu_k)B_{n,k}^{\mathsf T}\epsilon_{n,k}^{(i)}$, and multiplying by the fixed $A_{n,i}$ yields Eq.~\eqref{eq:appendix_local_gradient}.
Since $w_k$ does not depend on $\theta$, $w_kg_{k,n,i}=(\nu_k/\bar\nu)(\Delta t_{\max}/\Delta t_k)(\Delta t_k/\nu_k)A_{n,i}B_{n,k}^{\mathsf T}\epsilon_{n,k}^{(i)}$, which simplifies to Eq.~\eqref{eq:appendix_scaled_gradient}.
\end{proof}

The factor $\Delta t_k/\nu_k$ in Eq.~\eqref{eq:appendix_local_gradient} is set by the sampling schedule.
The weight $w_k$ removes it, so that the remaining differences between steps come from the advantage, the drift Jacobian, and the sampled noise.

\subsection{Variance-Based Step Allocation}
\label{sec:timestep_allocation}

Fix the base model, $N$ conditions, and for each step $k$ the prefix $z_{n,k}$ and deterministic continuation.
Let $R_{n,k}$ be the terminal reward obtained by sampling one transition at step $k$, with mean $\eta_{n,k}$ and variance $\tau_{n,k}^2$, and let $T_k=(N^{-1}\sum_n\tau_{n,k}^2)^{1/2}>0$.
Allocating $m_k$ independent branches per condition to step $k$, with $\sum_k m_k=M$, we estimate $U=(NK)^{-1}\sum_{n,k}\eta_{n,k}$ by the average $\widehat U$ of the per-group sample means.

\begin{proposition}[Variance-optimal allocation]
\label{prop:timestep_allocation}
$\widehat U$ is unbiased, with $\operatorname{Var}(\widehat U)=(NK^2)^{-1}\sum_k T_k^2/m_k$.
Over positive real allocations with $\sum_km_k=M$, this variance is uniquely minimized by
\begin{equation}
 m_k^*=M\frac{T_k}{\sum_{j}T_j},\qquad q_k^*=\frac{T_k}{\sum_{j}T_j}.
 \label{eq:appendix_optimal_allocation}
\end{equation}
\end{proposition}

\begin{proof}
Unbiasedness follows from linearity of expectation.
By independence, each group mean has variance $\tau_{n,k}^2/m_k$ and the groups are uncorrelated, so $\operatorname{Var}(\widehat U)=(NK)^{-2}\sum_{n,k}\tau_{n,k}^2/m_k=(NK^2)^{-1}\sum_k T_k^2/m_k$.
By the Cauchy--Schwarz inequality, $(\sum_kT_k)^2\le(\sum_kT_k^2/m_k)(\sum_km_k)$, so $\sum_kT_k^2/m_k\ge(\sum_kT_k)^2/M$, with equality if and only if $m_k\propto T_k$; the budget constraint fixes the constant, giving Eq.~\eqref{eq:appendix_optimal_allocation}.
\end{proof}

DreamTamer uses the empirical spread $S(k)$ of Eq.~\eqref{eq:timestep_sensitivity} as an estimate of $T_k$.
The two coincide when the reward spread at step $k$ is similar across conditions; in general $S(k)$ estimates the mean, and $T_k$ the root mean square, of the per-condition standard deviations.

\subsection{DiffusionNFT on DreamDojo}
\label{sec:dreamdojo_nft_comparison}
We compare DreamTamer, Flow-GRPO Fast, and DiffusionNFT~\citep{zheng2026diffusionnft} on DreamDojo 2B. All three runs use 32 H20 GPUs and a joint visual and motion reward. DiffusionNFT uses $\beta=0.1$ and averages the loss over 34 re-noising times per generated sample. Every 20 optimizer steps, we evaluate the same 32 validation conditions with four fixed seeds per condition.
\begin{table}[H]
\centering
\apptablestyle
\caption{DreamDojo 2B method settings. The DreamTamer column describes the released training recipe. All methods use 32 H20 GPUs, rank-64 LoRA, 35 denoising steps, and 16 conditions with 16 generated samples each per optimizer update. DiffusionNFT samples re-noising times without replacement. The GRPO methods sample a transition in the denoising rollout.}
\label{tab:dreamdojo_nft_settings}
\begin{tabular*}{\linewidth}{@{\extracolsep{\fill}}llll@{}}
\toprule
Setting & DiffusionNFT & Flow-GRPO Fast & DreamTamer (Ours) \\
\midrule
Learning rate & $4\times 10^{-5}$ & $4\times 10^{-5}$ & $4\times 10^{-5}$ \\
Training times per sample & 34 & 1 & 1 \\
Timestep sampling & Uniform & Uniform & Fixed (variance-based) \\
Timestep loss weighting & Mean over sampled times & Unit weight & Noise and inverse step size \\
KL coefficient & $10^{-4}$ & $0.1$ & $0.1$ \\
NFT guidance $\beta$ & $0.1$ & -- & -- \\
\bottomrule
\end{tabular*}
\end{table}
\begin{figure}[H]
\centering
\includegraphics[width=\linewidth]{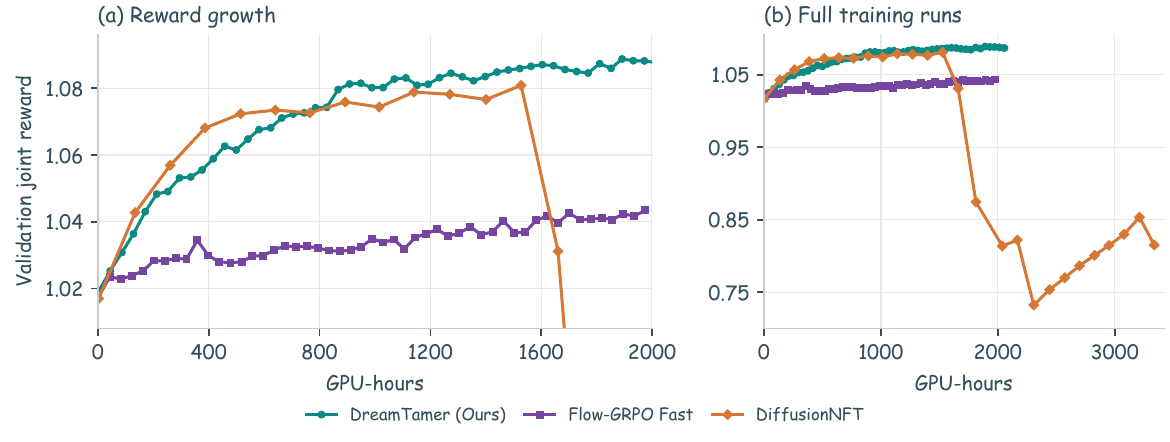}
\caption{DreamDojo validation curves for the joint reward $0.4 R_{\mathrm{sim}}+0.6 R_{\mathrm{FDCE}}$, where $R_{\mathrm{FDCE}}$ is the normalized motion reward. The left panel shows the first 2,000 GPU-hours at a finer vertical scale. The right panel shows every logged evaluation. Each marker averages the predictions with valid tracks from the fixed panel of 128 predictions. GPU-hours are logged elapsed hours multiplied by 32.}
\label{fig:dreamdojo_nft_validation}
\end{figure}
DiffusionNFT improves rapidly at first and soon plateaus. Its validation joint reward peaks at 1.0808 at step 240 (about 1,530 GPU-hours), then drops sharply and finishes at 0.8151. DreamTamer improves at a comparable rate early on and remains stable through the end of training, surpassing DiffusionNFT's peak with a reward of 1.0888 and finishing at 1.0869. Flow-GRPO Fast finishes at 1.0434. Table~\ref{tab:dreamdojo_nft_validation} compares prediction quality on the full short- and long-rollout evaluation sets.
\begin{table}[H]
\centering
\apptablestyle
\caption{DreamDojo prediction quality on the full short (1,000 conditions) and long (750 conditions) evaluation sets, with four seeds per condition. FDCE is capped at 100 pixels, and unscorable predictions receive 100. \textbf{Bold} marks the best value per column and horizon.}
\label{tab:dreamdojo_nft_validation}
\begin{tabular}{llrrrr}
\toprule
Horizon & Model & PSNR $\uparrow$ & LPIPS $\downarrow$ & SSIM $\uparrow$ & FDCE $\downarrow$ \\
\midrule
Short & DreamDojo & 21.68 & 0.121 & 0.836 & 11.16 \\
Short & Flow-GRPO Fast & 22.21 & 0.114 & 0.845 & 10.43 \\
Short & DiffusionNFT & 23.03 & 0.104 & 0.855 & 9.74 \\
Short & DreamTamer & \textbf{23.19} & \textbf{0.102} & \textbf{0.857} & \textbf{8.35} \\
\midrule
Long & DreamDojo & 19.39 & 0.189 & 0.779 & 18.66 \\
Long & Flow-GRPO Fast & 20.15 & 0.175 & 0.797 & 17.63 \\
Long & DiffusionNFT & 20.86 & 0.167 & 0.810 & 16.82 \\
Long & DreamTamer & \textbf{21.08} & \textbf{0.157} & \textbf{0.816} & \textbf{15.55} \\
\bottomrule
\end{tabular}
\end{table}

\section{Limitations and Future Work}
\label{sec:limitations}

\paragraph{Reward design.}
We explored only a limited set of reward designs.
A good reward for ACWMs should account for visual quality, action following, and physical plausibility at the same time.
These objectives do not always improve jointly, and no general reward yet captures all three.
Future work should investigate how to balance them and how to better assess the physical plausibility of predicted interactions.

\paragraph{Pretrained model and data quality.}
Our method relies on a reasonably capable pretrained model.
RL can reweight the probabilities of good and bad predictions, but offers limited benefit for interactions that the base model rarely predicts correctly.

RL training also requires high-quality data, and current datasets are often limited, particularly in the accuracy of action labels.
We believe millimeter-level action accuracy is important for predicting manipulation faithfully.
Noisy or misaligned action labels directly corrupt the policy gradient and weaken action conditioning.

\paragraph{Uncertainty versus unwanted variation.}
Our method does not distinguish spurious generative variation from genuine uncertainty caused by partial observability.
For example, if a contact state is not visible, several outcomes may be plausible.
Reducing cross-seed variation is beneficial when the differences reflect prediction errors, but eliminating all variation may also discard valid alternatives.
Future work could calibrate stochasticity to the available evidence, predicting consistently when the outcome is determined and retaining multiple hypotheses when it is not.

\fi
\end{document}